\documentclass[10pt,twocolumn,letterpaper]{article}

\usepackage[pagenumbers]{cvpr} % To force page numbers, e.g. for an arXiv version

\usepackage{tikz}
\usetikzlibrary{arrows.meta,positioning,calc}

\usepackage{microtype}
\usepackage[american]{babel}
\makeatletter
\newcommand{\bfsection}[2][.]{\vspace{.5em}\noindent\textbf{#2#1}%
  \clubpenalty\@M\everypar{\clubpenalty\@clubpenalty\everypar{}}}
\makeatother

\DeclareMathOperator*{\argmax}{arg\,max}

\usepackage{dblfloatfix}
\usepackage{placeins}
\usepackage{needspace}
\usepackage{colortbl} % row colors in Table 1
\usepackage{makecell} % vertically centered multiline table headings
\usepackage{multirow} % shared reference scores across guidance windows
\usepackage{arydshln} % dashed separators in tables
\usepackage{algorithm}
\usepackage{algpseudocode}


\definecolor{cvprblue}{rgb}{0.21,0.49,0.74}
\usepackage[pagebackref,breaklinks,colorlinks,allcolors=cvprblue]{hyperref}

\usepackage[capitalize]{cleveref}
\crefname{figure}{Fig.}{Figs.}
\crefname{equation}{Eq.}{Eqs.}
\crefname{section}{Sec.}{Secs.}
\Crefname{section}{Section}{Sections}
\Crefname{table}{Table}{Tables}
\crefname{table}{Tab.}{Tabs.}

\def\confName{CVPR}
\def\confYear{2027}

\title{Physics First, Aesthetics Later: Efficient Inference-Time\\Reward Alignment for Video Generation}

\author{
Zixiang Zhao$^{1}$\quad
Yanfei Gong$^{2}$\quad
Hyojun Go$^{1}$\quad
Ping Liu$^{2}$\quad
Konrad Schindler$^{1}$\\[1mm]
$^{1}$ ETH Z\"urich\quad
$^{2}$ Zhejiang University\\
{\small\urlstyle{same}{Project page:} \url{https://pala-video.github.io}}\\
{\small\ttfamily zixiang.zhao@ethz.ch}
}

\begin{document}
\maketitle

\begin{abstract}
Generating visually appealing videos with plausible physical dynamics requires aligning distinct objectives under a limited inference budget.
For conventional Best-of-$N$ selection, one must fully generate every candidate, while reward guidance on decoded videos incurs repeated reconstruction and differentiation costs.
We propose \textbf{PALA} (\textbf{P}hysics-first, \textbf{A}esthetics-\textbf{L}ater \textbf{A}lignment), a framework that reallocates inference compute across denoising stages to efficiently align physical plausibility and visual quality.
Motivated by the observation that, during denoising, structure and motion emerge before detailed appearance, PALA separates physics-based selection from aesthetic refinement.
Many independent trajectories are explored but ranked and pruned early with the help of a learned surrogate function for a physics reward, derived from a latent world model.
Pruning avoids completing implausible candidates, thus enabling a larger initial candidate pool under the same inference budget.
PALA then applies late denoising steps with aesthetic gradients only to the best candidate trajectory, limiting interference with structure and motion.
Both stages adapt reward stitching to score noisy video latents directly and avoid intermediate video decoding, while keeping the generator parameters fixed.
Experiments with Wan2.2 and Cosmos3-Nano demonstrate that PALA improves both physical plausibility and aesthetic quality, while at the same time reducing inference cost.
Systematic analyses further support PALA's staged alignment strategy across denoising stages.
\end{abstract}

\section{Introduction}
\label{sec:intro}

% Native vector teaser. All diagram dimensions follow the current column width.
% Charcoal: exploration; blue: physics pruning; orange: aesthetics; yellow: stitching.
% Seed dots, pruning crosses/gates, and dark stitch outlines also distinguish roles.
% Type sizes: method titles 8.2 pt; all other diagram text 7 pt.
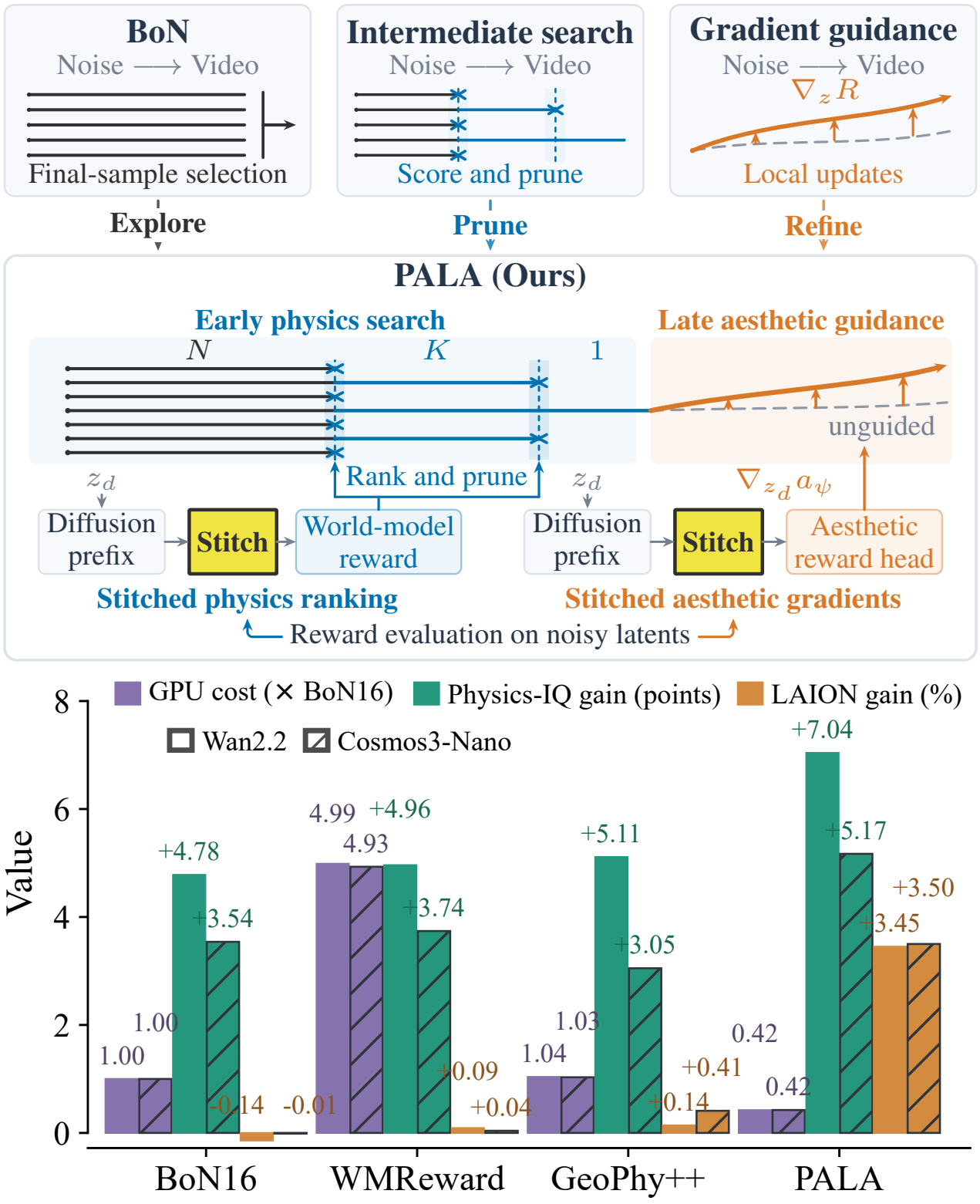
\begin{figure}[!t]
\centering
\definecolor{palaInk}{HTML}{26364A}
\definecolor{palaMuted}{HTML}{748091}
\definecolor{palaBorder}{HTML}{DCE3EB}
\definecolor{palaSoft}{HTML}{F7F9FC}
\definecolor{palaExplore}{HTML}{303030}
\definecolor{palaPhysics}{HTML}{0072B2}
\definecolor{palaAesthetic}{HTML}{D97826}
\definecolor{palaStitch}{HTML}{F0E442}
\begin{tikzpicture}[
  x=\linewidth,y=1cm,
  font=\fontsize{7}{8}\selectfont,
  text=palaInk,
  line cap=round,line join=round,
  >={Stealth[length=1.05mm,width=.85mm]},
  every node/.style={inner sep=0pt,outer sep=0pt},
  baseline/.style={draw=palaMuted!80,line width=.6pt},
  exploration/.style={draw=palaExplore,line width=.75pt},
  physics/.style={draw=palaPhysics,line width=.85pt},
  guided/.style={draw=palaAesthetic,line width=1.05pt},
  method title/.style={font=\bfseries\fontsize{8.2}{9.2}\selectfont},
  section title/.style={font=\bfseries\fontsize{7}{8}\selectfont},
  small label/.style={font=\fontsize{7}{8}\selectfont},
  component/.style={rounded corners=1.6pt,line width=.45pt},
  component text/.style={align=center,font=\fontsize{7}{8}\selectfont}
]
\path[use as bounding box] (0,-.24) rectangle (1,5.42);

% Three established mechanisms, shown at equal scale.
\foreach \xl/\xr in {0/.315,.3425/.6575,.685/1} {
  \path[rounded corners=2.4pt,draw=palaBorder,fill=palaSoft,line width=.45pt]
    (\xl,3.76) rectangle (\xr,5.40);
}
\node[method title] at (.158,5.17) {BoN};
\node[method title] at (.50,5.17) {Intermediate search};
\node[method title] at (.843,5.17) {Gradient guidance};
\foreach \xc in {.158,.50,.843} {
  \node[small label,text=palaMuted] at (\xc,4.89)
    {Noise $\longrightarrow$ Video};
}

% BoN completes every path, then selects a terminal sample.
\foreach \yy in {4.63,4.50,4.37,4.24,4.11} {
  \draw[exploration] (.025,\yy) -- (.247,\yy);
  \fill[palaExplore] (.025,\yy) circle[radius=.5pt];
}
\draw[draw=palaExplore,line width=.7pt] (.266,4.09) -- (.266,4.65);
\draw[->,exploration] (.266,4.37) -- (.300,4.37);
\node[small label,text=palaExplore] at (.158,3.93) {Final-sample selection};

% Progressive pruning is one representative form of intermediate search.
\fill[palaPhysics!7] (.457,4.06) rectangle (.477,4.68);
\fill[palaPhysics!7] (.557,4.06) rectangle (.577,4.68);
\foreach \xx in {.467,.567} {
  \draw[draw=palaPhysics,line width=.5pt,dash pattern=on 1pt off 1.4pt]
    (\xx,4.06) -- (\xx,4.68);
}
\foreach \yy in {4.63,4.37,4.24,4.11,4.50} {
  \draw[exploration,line width=.65pt] (.362,\yy) -- (.467,\yy);
  \fill[palaExplore] (.362,\yy) circle[radius=.5pt];
}
\foreach \yy in {4.50,4.24} {
  \draw[physics,line width=.7pt] (.467,\yy) -- (.567,\yy);
}
\foreach \yy in {4.63,4.37,4.11} {
  \draw[palaPhysics,line width=.7pt] (.460,\yy-.035) -- (.474,\yy+.035);
  \draw[palaPhysics,line width=.7pt] (.460,\yy+.035) -- (.474,\yy-.035);
}
\draw[palaPhysics,line width=.7pt] (.560,4.465) -- (.574,4.535);
\draw[palaPhysics,line width=.7pt] (.560,4.535) -- (.574,4.465);
\draw[physics,line width=.7pt] (.567,4.24) -- (.638,4.24);
\node[small label,text=palaPhysics] at (.50,3.93) {Score and prune};

% Guided and unguided paths use the same visual grammar here and in PALA.
\draw[baseline,densely dashed] (.708,4.15)
  .. controls (.790,4.27) and (.890,4.17) .. (.975,4.32);
\draw[->,guided] (.708,4.15)
  .. controls (.790,4.43) and (.890,4.40) .. (.975,4.62);
\fill[palaAesthetic] (.708,4.15) circle[radius=.6pt];
\draw[->,draw=palaAesthetic,line width=.6pt] (.773,4.21) -- (.773,4.31);
\draw[->,draw=palaAesthetic,line width=.6pt] (.854,4.24) -- (.854,4.43);
\draw[->,draw=palaAesthetic,line width=.6pt] (.935,4.28) -- (.935,4.52);
\node[small label,text=palaAesthetic] at (.844,4.66) {$\nabla_z R$};
\node[small label,text=palaAesthetic] at (.843,3.93) {Local updates};

% These are conceptual links between strategies, not new trajectory branches.
\foreach \xc/\txt/\col in {.158/Explore/palaExplore,.50/Prune/palaPhysics,.843/Refine/palaAesthetic} {
  \draw[->,draw=\col!80,line width=.65pt] (\xc,3.72) -- (\xc,3.29);
  \node[section title,fill=white,inner xsep=3pt,inner ysep=1pt,text=\col]
    at (\xc,3.51) {\txt};
}

% PALA: the same operations, assigned to different objectives and time windows.
\path[rounded corners=3pt,draw=palaBorder,fill=white,line width=.65pt]
  (0,-.22) rectangle (1,3.25);
\node[method title] at (.500,3.06) {PALA (Ours)};

\node[section title,text=palaPhysics]
  at (.325,2.68) {Early physics search};
\node[section title,text=palaAesthetic]
  at (.820,2.68) {Late aesthetic guidance};
\path[rounded corners=2pt,fill=palaPhysics!5] (.025,1.46) rectangle (.650,2.55);
\path[rounded corners=2pt,fill=palaAesthetic!8] (.665,1.46) rectangle (.975,2.55);
\fill[palaPhysics!15] (.330,1.50) rectangle (.350,2.35);
\fill[palaPhysics!15] (.540,1.50) rectangle (.560,2.35);
\foreach \xx in {.340,.550} {
  \draw[draw=palaPhysics,line width=.55pt,dash pattern=on 1pt off 1.4pt]
    (\xx,1.50) -- (\xx,2.35);
}

% A wider independent initial pool, then N -> K -> 1 adaptive pruning.
\foreach \yy in {2.28,2.16,2.04,1.92,1.80,1.68,1.56} {
  \draw[exploration] (.065,\yy) -- (.340,\yy);
  \fill[palaExplore] (.065,\yy) circle[radius=.65pt];
}
\foreach \yy in {2.16,1.92,1.68} {
  \draw[physics] (.340,\yy) -- (.550,\yy);
}
\foreach \yy in {2.28,2.04,1.80,1.56} {
  \draw[palaPhysics,line width=.7pt] (.332,\yy-.035) -- (.348,\yy+.035);
  \draw[palaPhysics,line width=.7pt] (.332,\yy+.035) -- (.348,\yy-.035);
}
\foreach \yy in {2.16,1.68} {
  \draw[palaPhysics,line width=.7pt] (.542,\yy-.035) -- (.558,\yy+.035);
  \draw[palaPhysics,line width=.7pt] (.542,\yy+.035) -- (.558,\yy-.035);
}
\draw[physics] (.550,1.92) -- (.665,1.92);
\node[text=palaExplore] at (.200,2.44) {$N$};
\node[text=palaPhysics] at (.445,2.44) {$K$};
\node[text=palaPhysics] at (.610,2.44) {$1$};

% Only the survivor is guided; dashed continuation is the unguided reference.
\draw[baseline,densely dashed] (.665,1.92)
  .. controls (.770,1.95) and (.885,1.93) .. (.970,1.99);
\draw[->,guided,line width=1.2pt] (.665,1.92)
  .. controls (.765,2.09) and (.885,2.12) .. (.970,2.31);
\draw[->,draw=palaAesthetic,line width=.7pt] (.745,1.94) -- (.745,2.03);
\draw[->,draw=palaAesthetic,line width=.7pt] (.835,1.95) -- (.835,2.12);
\draw[->,draw=palaAesthetic,line width=.7pt] (.925,1.97) -- (.925,2.23);
\node[small label,anchor=east,text=palaMuted]
  at (.958,1.77) {unguided};

% Two distinct stitched interfaces: frozen diffusion prefix -> adapter -> reward head.
% No intermediate clean-video reconstruction or VAE decoding is involved.
\foreach \xl/\xr in {.035/.165,.535/.665} {
  \path[component,draw=palaBorder,fill=palaSoft] (\xl,.52) rectangle (\xr,1.07);
}
\foreach \xl/\xr in {.190/.280,.690/.780} {
  \path[component,rounded corners=.25pt,draw=palaExplore,fill=palaStitch,line width=.85pt]
    (\xl,.52) rectangle (\xr,1.07);
}
\path[component,draw=palaPhysics!40,fill=palaPhysics!7] (.300,.52) rectangle (.470,1.07);
\path[component,draw=palaAesthetic!45,fill=palaAesthetic!9] (.805,.52) rectangle (.965,1.07);
\foreach \xc in {.100,.600} {
  \node[component text] at (\xc,.795) {Diffusion\\prefix};
  \node[small label,text=palaMuted] at (\xc,1.31) {$z_d$};
  \draw[->,draw=palaMuted,line width=.55pt] (\xc,1.20) -- (\xc,1.08);
}
\foreach \xc in {.235,.735} {
  \node[component text,text=palaExplore] at (\xc,.795) {\textbf{Stitch}};
}
\node[component text,text=palaPhysics] at (.385,.795) {World-model\\reward};
\node[component text,text=palaAesthetic] at (.885,.795) {Aesthetic\\reward head};
\foreach \xa/\xb in {.165/.190,.280/.300,.665/.690,.780/.805} {
  \draw[->,draw=palaMuted,line width=.55pt] (\xa,.795) -- (\xb,.795);
}

% The physics surrogate supplies scores; candidate rankings drive adaptive pruning.
\draw[draw=palaPhysics,line width=.6pt] (.385,1.07) -- (.385,1.18);
\draw[draw=palaPhysics,line width=.6pt] (.340,1.18) -- (.550,1.18);
\draw[->,draw=palaPhysics,line width=.6pt] (.340,1.18) -- (.340,1.49);
\draw[->,draw=palaPhysics,line width=.6pt] (.550,1.18) -- (.550,1.49);
\node[small label,text=palaPhysics]
  at (.445,1.34) {Rank and prune};
% Aesthetic differentiation supplies the late latent updates.
\draw[->,draw=palaAesthetic,line width=.65pt] (.885,1.07) -- (.885,1.62);
\node[small label,anchor=east,text=palaAesthetic]
  at (.855,1.29) {$\nabla_{z_d} a_\psi$};
\node[section title,text=palaPhysics]
  (physics-ranking) at (.250,.29) {Stitched physics ranking};
\node[section title,text=palaAesthetic]
  (aesthetic-gradients) at (.750,.29) {Stitched aesthetic gradients};
\node[small label,text=palaInk]
  (latent-evaluation) at (.500,-.02) {Reward evaluation on noisy latents};
% The shared noisy-latent evaluation principle supports both stitched interfaces.
\draw[->,draw=palaPhysics,line width=.6pt,rounded corners=1.2pt,shorten >=1.2pt]
  ([xshift=-2pt]latent-evaluation.west) -| (physics-ranking.south);
\draw[->,draw=palaAesthetic,line width=.6pt,rounded corners=1.2pt,shorten >=1.2pt]
  ([xshift=2pt]latent-evaluation.east) -| (aesthetic-gradients.south);
\end{tikzpicture}

\vspace{3pt}
\includegraphics[width=\linewidth]{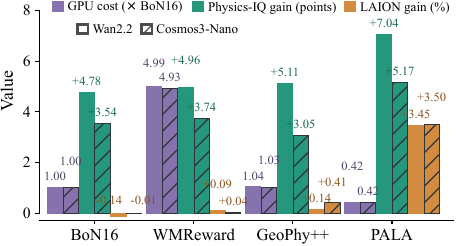}
\caption{
Inference-time alignment strategies \vs our PALA.
Top: BoN selects after completing all candidates; intermediate search reallocates compute during denoising (pruning shown); gradient guidance updates trajectories locally.
PALA combines early physics-guided trajectory search with late aesthetic refinement using stitched rewards on noisy latents.
Bottom: PALA achieves higher Physics-IQ (physical plausibility) and LAION (aesthetic quality) scores at lower GPU cost than BoN-16, WMReward~\cite{Yuan_2026_CVPR}, and GeoPhy++~\cite{interno2026geophys} on both Wan2.2~\cite{wan2025wan} and Cosmos3-Nano~\cite{nvidia2026cosmos3}.
}
\label{fig:pala_teaser}
\end{figure}

\begin{figure}[t]
\centering
\includegraphics[width=\linewidth]{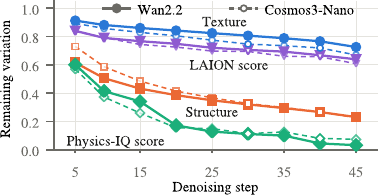}
\caption{
Remaining variation after GLASS trajectory splitting.
We branch a shared intermediate state at different denoising steps and compare the completed videos.
Values near 1 indicate variation comparable to independent generations, while values near 0 indicate little remaining variation.
On Wan2.2 and Cosmos3-Nano, Physics-IQ and coarse-structure differences shrink faster than texture and LAION-score differences, which remain substantial late in denoising. See \cref{sec:motivation} for further analysis.
}
\label{fig:glass_commitment}
\end{figure}

Video generators can produce detailed, visually compelling scenes while violating basic physics constraints~\cite{motamed2026physicsiq,bansal2025videophy}.
\Eg, objects may change shape during contact, liquids may fail to accumulate, and object motion trajectories may become inconsistent across frames.
Such incorrect object motions and interactions can hardly be rectified by refining texture and visual details.
Inference-time alignment~\cite{chung2023dps, uehara2025tutorial, singhal2025general} offers a way to improve both physical plausibility and visual quality while keeping the generator fixed, but evaluating and guiding video trajectories is expensive.
Under a limited inference budget, one must decide \emph{when to evaluate which reward and how to allocate compute across candidate trajectories.}

Diffusion models exhibit coarse-to-fine behavior~\cite{rissanen2023generative,wu2024freeinit}. Whether alignment is effective, therefore, depends on whether the effort is spent on the right portion of the denoising process.
To study when different video properties become stable, we perform GLASS trajectory-splitting experiments~\cite{holderrieth2026glass} on Wan2.2~\cite{wan2025wan} and Cosmos3-Nano~\cite{nvidia2026cosmos3}.
At each tested denoising step, we branch multiple continuations from a shared intermediate state using independent stochastic perturbations, then compare the completed videos under the same conditioning.
As splitting is delayed, differences in Physics-IQ scores and coarse structure shrink faster than those in texture and aesthetic scores, which retain substantial relative variation late in denoising (\cref{fig:glass_commitment}).
These observations motivate a staged allocation of inference compute, where physical plausibility is prioritized early, and detailed appearance is refined in later denoising steps.

Common inference-time alignment strategies include final-sample selection, search over intermediate trajectories, and gradient guidance (\cref{fig:pala_teaser}).
Best-of-$N$ (BoN) completes $N$ independent trajectories before selecting the highest-scoring video. In this way, independent candidates are explored using only reward rankings, but one is limited to choosing among a few candidates and incurs the full generation cost for all rejected samples.
Intermediate search reallocates computation during denoising through particle resampling~\cite{singhal2025general}, tree search~\cite{zhang2026classical}, or progressive seed pruning~\cite{guimaraes2026psp}.
Gradient guidance uses a differentiable reward to actively refine the trajectory rather than only select from a given set, but depends on the local derivatives being informative and incurs compute cost for backpropagation.

Arguably, gradient guidance is more suitable for local appearance refinement. In contrast, correcting incorrect physics amounts to changing large motion and interaction patterns that span multiple frames, making it difficult to obtain reliable gradients. This is even harder because such large patterns emerge early during denoising, when a reward must cover many different possible continuations. 
There have been attempts to derive ranking scores for physical plausibility from world models~\cite{Yuan_2026_CVPR}, but in their reported comparisons on Physics-IQ~\cite{motamed2026physicsiq}, gradient-only guidance does not greatly change the scores, whereas BoN yields larger gains.
These observations motivate BoN-style exploration for early-stage physical alignment, using rewards to select among diverse outcomes rather than relying on local gradients to correct them.
To avoid fully denoising every candidate, we move selection into the denoising process through intermediate trajectory search with adaptive pruning.
Once a physically meaningful trajectory has been selected, one is faced with the very different alignment task of refining its colors, textures, and local details.
For this refinement, sampling and selecting candidates as in BoN is a very inefficient optimization strategy compared to direct, gradient-based updating.
Appearance refinement based on aesthetic gradients is not only more efficient; it also has the advantage that updates are local, limiting interference with the already established physically plausible large-scale structure and motion patterns.

Building on these considerations, we propose \textbf{PALA} (\textbf{P}hysics-first, \textbf{A}esthetics-\textbf{L}ater \textbf{A}lignment), an alignment scheme that efficiently allocates inference compute between early physics-guided intermediate trajectory search and late aesthetic refinement via gradient guidance.
To rank independently sampled trajectories when only their intermediate latents are known, we learn a surrogate function which we supervise by assessing the surprise of the final, denoised video with a latent world model.
The predicted ranking stability guides adaptive pruning of the candidate trajectories until only a single best candidate survives.
That trajectory is then further refined with aesthetic gradient guidance during the remaining late denoising steps.
Discarding less promising trajectories before detailed appearance synthesis frees up computation, which can be used to sample a larger, more diverse initial candidate pool under the same total budget.

To realize these savings, scoring candidates and computing aesthetic gradients must also be inexpensive.
However, the conventional way to evaluate rewards requires clean denoised videos and therefore incurs the cost of reconstruction and decoding. Gradient guidance additionally requires backpropagation through that long chain~\cite{song2023lossguided,go2026stitchvm}.
To reduce these costs, we adapt the construction of StitchVM~\cite{go2026stitchvm} and employ model stitching to approximate both reward functions: by fitting a suitable adapter, the early layers of the (pretrained) diffusion model are stitched to the late layers of a (pretrained) reward model, to obtain a model capable of predicting reward scores directly from noisy latents.
The two resulting interfaces output physics rankings and aesthetic gradients without intermediate video reconstruction or decoding, while keeping the generator fixed.

Our contributions are threefold:
\begin{itemize}[leftmargin=*,labelindent=\parindent,itemsep=0cm,topsep=0cm,parsep=0pt]
\item We cast alignment of physics and aesthetics as a resource allocation problem and study how to efficiently use inference compute. This yields a staged process that first optimizes physical plausibility by sampling and selection, then refines aesthetics via gradient guidance.
\item To implement that process, we develop PALA, which combines: adaptive intermediate trajectory pruning guided by a latent world-model physics reward; aesthetic gradient guidance for the most promising candidate; and acceleration of both alignment stages through stitched reward models that are capable of estimating scores directly from noisy video latents.
\item We evaluate physical and aesthetic quality as functions of inference cost, demonstrating improved physics-aesthetics-compute trade-offs, and empirically support our allocation scheme by targeted manipulations of the diffusion schedule as well as spectral analysis.
\end{itemize}

\section{Related Work}
\label{sec:related}

\bfsection{Video generation and physical plausibility}
Recent video diffusion models generate visually compelling videos~\cite{ho2022video,blattmann2023align,wan2025wan}, yet benchmarks reveal failures in physical commonsense~\cite{bansal2025videophy,motamed2026physicsiq, meng2024towards, gu2026phyworldbench}.
Controlled simulations and object-level measurements further probe physical generalization and consistency~\cite{kang2024far,guo2025t2vphysbench,chen2026pvbench}.
Training-based methods incorporate physics through explicit conditioning~\cite{wang2025wisa}, simulation-derived priors~\cite{narayanan2026phyco}, latent dynamics~\cite{shen2026phantom}, 3D feature alignment~\cite{xiong2026physalign}, or preference optimization~\cite{chen2026hierarchical,yang2026physpo}.
At inference time, PhysGen~\cite{liu2024physgen} simulates rigid-body motion before refining appearance, PhyT2V~\cite{xue2025phyt2v} iteratively revises prompts, and WMReward~\cite{Yuan_2026_CVPR}, GeoPhys~\cite{interno2026geophys}, and Proprio~\cite{hassan2026proprio} score candidates using latent prediction errors, frame-embedding geometry, and the generator's own flow residuals.

\bfsection{Reward alignment of visual generative models}
Reward signals include graded perceptual and aesthetic image ratings~\cite{talebi2018nima}, pairwise preferences over text-conditioned images~\cite{xu2023imagereward, wu2023human, kirstain2023pick}, and video feedback on motion, temporal consistency, and text alignment~\cite{he2024videoscore}.
Generator adaptation uses reinforcement learning over denoising trajectories~\cite{black2024training}, reward differentiation through sampling~\cite{clark2024draft}, or paired-preference objectives~\cite{wallace2024diffusiondpo}.
Competing rewards are addressed through Pareto-aware training or inference-time combinations of reward-specific search directions~\cite{lee2024parrot,yao2026srsoup}.

\bfsection{Inference-time scaling and reward-guided sampling}
Beyond Best-of-$N$ selection, inference-time search explores initializations or intermediate continuations~\cite{ma2025inference,zhang2026classical}, resamples particles~\cite{wu2023practical,singhal2025general}, or progressively prunes candidates~\cite{guimaraes2026psp}.
Gradient guidance uses classifier scores, measurement constraints, or differentiable losses~\cite{dhariwal2021diffusion,chung2023dps,song2023lossguided}.
At noisy states, guidance can evaluate a clean-output objective on a Tweedie estimate of the clean sample~\cite{song2023lossguided}.
To bypass the bias and cost of the Tweedie estimate, recent methods learn to score partially denoised latents directly~\cite{go2026stitchvm,zhao2026latsearch}.

\bfsection{Denoising dynamics and stage-dependent control}
Prior work has examined how different properties emerge during denoising~\cite{gagneux2025generation, go2023addressing, lee2024multi, choi2022perception, kim2025denoising}.
Frequency-based studies describe coarse-to-fine denoising~\cite{rissanen2023generative,choi2022perception} and link low spatiotemporal frequencies to subject appearance and temporal consistency~\cite{wu2024freeinit}.
Stage-dependent methods control when guidance is applied, either by restricting classifier-free guidance to intermediate noise levels~\cite{kynkaanniemi2024guidance} or by using motion priors from a few-step sample to guide full denoising~\cite{han2026phaselock}.

\bfsection{Positioning of PALA}
PALA builds on latent world-model rewards~\cite{Yuan_2026_CVPR}, candidate search~\cite{ma2025inference,guimaraes2026psp}, and reward evaluation on noisy latents~\cite{go2026stitchvm}.
It reallocates compute between early physics-guided pruning based on the stability of predicted rankings and late aesthetic gradient refinement.
Early stopping permits a larger initial pool under the same budget.
Adapting reward stitching~\cite{go2026stitchvm} to both stages accelerates scoring and guidance without full video generation.

\section{PALA: Efficient Inference-Time Alignment}
\label{sec:method}
\begin{figure*}[t]
\centering
\includegraphics[width=\textwidth]{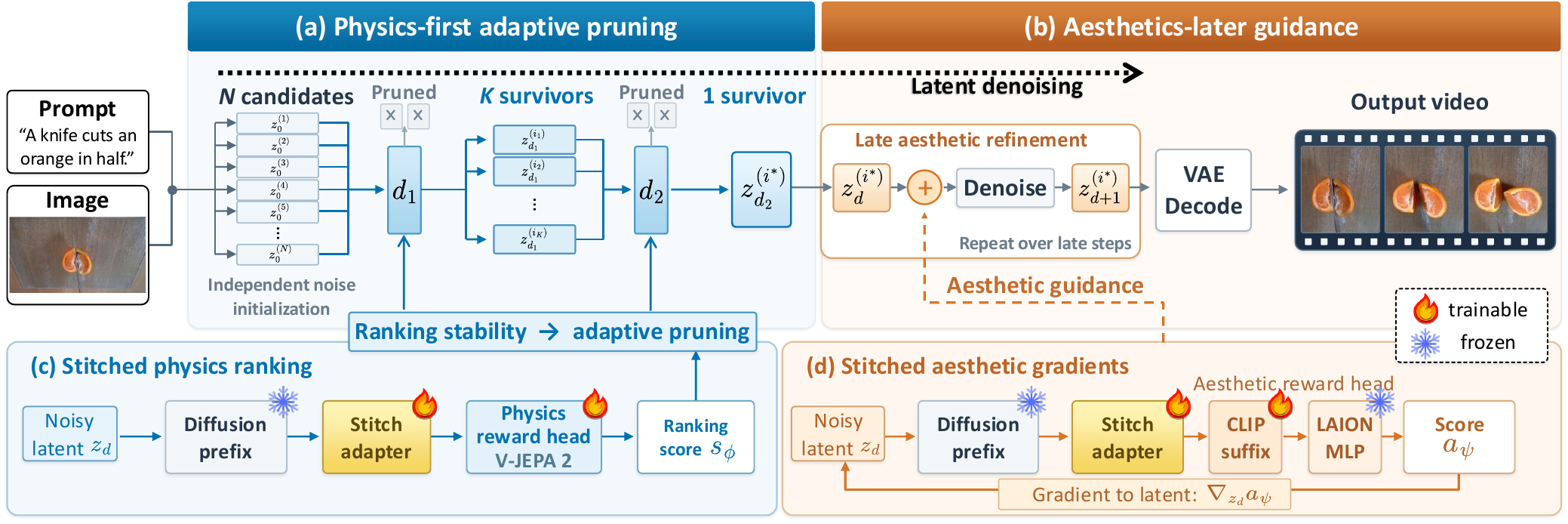}
\caption{Overview of PALA.
Independent trajectories are adaptively pruned from $N$ to $K$ and then to one using a stitched physics model trained to predict terminal-surprise rankings.
Only the surviving trajectory receives late gradient guidance from a separate stitched aesthetic model.
Both models operate directly on noisy latents without intermediate video decoding.
}
\label{fig:pala_method}
\end{figure*}

PALA allocates inference compute between early physics-guided trajectory search and late aesthetic refinement (\cref{fig:pala_method}).
Both stages use stitched rewards on noisy latents while keeping the generator fixed.

\subsection{Motivation}
\label{sec:motivation}

Physical plausibility depends on structure, motion, and interactions, while aesthetic refinement can improve fine appearance within an established scene.
Prior work identifies a coarse-to-fine diffusion bias~\cite{rissanen2023generative} and links low spatiotemporal frequencies to subject appearance and temporal consistency~\cite{wu2024freeinit}.
These observations suggest that the two objectives may benefit from different intervention windows.
We test this hypothesis by measuring how much physical and aesthetic variation remains after different denoising steps.

\bfsection{GLASS trajectory splitting}
For each prompt and conditioning image, we generate a 50-step parent trajectory.
At each tested step, we create several continuations from the same saved state, replacing only the next update with stochastic GLASS transitions~\cite{holderrieth2026glass} using independent random draws.
All continuations then finish deterministically under unchanged conditioning.
Repeating this procedure at different steps of the original parent reveals how much the final output can still change after a shared generation history.
We compare completed videos using Physics-IQ~\cite{motamed2026physicsiq}, LAION aesthetic scores~\cite{schuhmann2022aesthetic}, spatially low-pass-filtered frames for coarse structure, and high-frequency residuals for texture.
As splitting is delayed, physics-score and coarse-structure differences shrink faster than texture and aesthetic-score differences on both Wan2.2 and Cosmos3-Nano (\cref{fig:glass_commitment}).

In a complementary experiment, we compress the first or last 15 steps of a 50-step schedule into two updates over the same noise interval.
Early compression alters motion and coarse structure, reducing optical-flow energy by 40\% on Wan2.2 and 29\% on Cosmos3-Nano; late compression increases texture flicker by 26\% on both.
Together, these probes support selecting physical outcomes before detailed appearance is fully resolved, then refining aesthetics later to limit interference with established structure and motion.
Further experimental details are in the supplement (\cref{sec:s_glass}).

\subsection{Stage I: Physics-first adaptive pruning}
\label{sec:selection}

Let $c$ denote the conditioning input: a text prompt and an optional conditioning image.
For $d=0,\ldots,T-1$, the $d$-th denoising step maps the latent $z_d$ at noise level $\sigma_d$ to $z_{d+1}$ at noise level $\sigma_{d+1}$, where $\sigma_0>\cdots>\sigma_T$.
The VAE decoder $\mathcal{D}$ maps the latent $z_T$ to the video $x=\mathcal{D}(z_T)$.

\bfsection{World-model physics reward}
Following WMReward~\cite{Yuan_2026_CVPR}, we use V-JEPA~2~\cite{assran2025vjepa2} to score a video $x$ by how well its later frames can be predicted from its earlier frames in feature space.
In each temporal window (a contiguous segment of the video), V-JEPA~2 predicts later-frame token embeddings $\hat h_u$ from earlier frames.
Prediction surprise is the mean cosine distance between $\hat h_u$ and the target embeddings $h_u$ over all later-frame tokens $\mathcal U$:
\begin{equation}
 S(x)=\frac{1}{|\mathcal U|}\sum_{u\in\mathcal U}
 \left(1-\frac{\langle\hat h_u,h_u\rangle}
 {\|\hat h_u\|_2\|h_u\|_2}\right).
 \label{eq:terminal_surprise}
\end{equation}
The physics reward $R_{\mathrm p}(x)=-S(x)$ favors videos whose future token embeddings more closely match the predictions from their context frames.

\bfsection{Adaptive pruning}
PALA uses a stitched physics model to rank partially denoised trajectories and retain the most promising candidates.
We initialize $N$ independent trajectories under the same conditioning and progressively retain $K$ and then one.
To rank candidates before denoising is complete, we use the stitched model $s_\phi$ (\cref{sec:rewards}) to score each active trajectory $i$ at denoising step $d$:
\begin{equation}
 s_d^{(i)}=s_\phi(z_d^{(i)},\sigma_d,c).
 \label{eq:physics_readout}
\end{equation}

We rank candidates by increasing score in \cref{eq:physics_readout} to determine which ones to retain.
Because candidates can change rank as denoising progresses, we check whether the ranking persists across successive evaluations.
Let $d'$ and $d$ denote the previous and current evaluation steps, respectively.
For each candidate $i$ in the pool being compared, let $a_i=s_{d'}^{(i)}$ and $b_i=s_d^{(i)}$ be its scores at those two steps.
We measure agreement between the rankings induced by the score vectors $a$ and $b$:
\begin{equation}
 \kappa(a,b)=\frac{1}{|\mathcal Q|}
 \sum_{(i,j)\in\mathcal Q}
 \operatorname{sgn}\!\left[(a_i-a_j)(b_i-b_j)\right],
 \label{eq:rank_stability}
\end{equation}
where $\mathcal Q$ is the set of unordered candidate pairs with unequal scores at both evaluations.
Each pair contributes $+1$ if its relative order is preserved and $-1$ if it is reversed, so larger $\kappa$ indicates greater agreement between the two rankings.

For the $N\to K$ transition, we retain the $K$ candidates with the lowest current scores once $\kappa\geq\tau_1$ and the same three candidates occupy the top three positions in both rankings.
For the $K\to 1$ transition, we retain the top-ranked candidate once $\kappa\geq\tau_2$ and the same candidate ranks first in both evaluations.
We set $\tau_2>\tau_1$ to require stronger agreement before committing to a single trajectory.
If either transition reaches its preset deadline before meeting these conditions, we prune according to the ranking at that step.
Stopping discarded trajectories early saves denoising steps, allowing PALA to start from more seeds within the \mbox{same inference budget.}

\subsection{Stage II: Aesthetics-later gradient guidance}
\label{sec:guidance}

Once a trajectory is selected, we refine its appearance with a separate aesthetic objective during late denoising.

\bfsection{Aesthetic reward}
The LAION aesthetic predictor~\cite{schuhmann2022aesthetic}, also used in~\cite{black2024training,clark2024draft}, maps normalized CLIP embeddings~\cite{radford2021clip} to scalar ratings with a pretrained MLP.
For $M$ video frames, we maximize $R_{\mathrm a}(x)=M^{-1}\sum_{f=1}^{M}r_{\mathrm a}(x_f)$, where $r_{\mathrm a}$ is \mbox{the framewise predictor.}

At each step $d$ in the late guidance window $\mathcal W_{\mathrm a}$, we compute the aesthetic gradient for the selected trajectory:
\begin{equation}
 g_d=\nabla_{z_d}a_\psi(z_d,\sigma_d,c_{\mathrm a}),
 \label{eq:aesthetic_gradient}
\end{equation}
with $a_\psi$ a differentiable latent score learned from the clean-video aesthetic evaluator via reward stitching (\cref{sec:rewards}).
Before denoising continues, we update $z_d$ with a temporally smoothed, norm-scaled ascent step while keeping the first latent frame fixed. For details, see the supplement (\cref{sec:s_guidance}).

\subsection{Reward stitching for noisy video latents}
\label{sec:rewards}

Both stages require reward evaluation at intermediate denoising steps.
One approach is to estimate a clean latent using a Tweedie approximation~\cite{chung2023dps} and decode it before evaluating the video reward.
Evaluating the reward on a single clean prediction can introduce bias, and repeated decoding adds inference cost when scoring candidates for pruning or computing gradients for aesthetic guidance.
To bypass this approximation and the associated decoding overhead, we adapt StitchVM~\cite{go2026stitchvm} based on model stitching~\cite{go2026text}, connecting a frozen diffusion prefix to the retained layers of a pretrained reward model through a learned adapter (stitching layer).
Let $V_q$ denote the resulting scoring model, where $q\in\{\mathrm p,\mathrm a\}$ indexes the physics and aesthetic interfaces, respectively:
\begin{equation}
 V_q(z_d,\sigma_d,c_q)
 =H_q\!\left(B_q\!\left(F_{\theta}^{[1:m_q]}(z_d,\sigma_d,c_q)\right)\right),
 \label{eq:stitched_reward}
\end{equation}
where $\theta$ denotes the frozen generator parameters, $F_{\theta}^{[1:m_q]}$ comprises its first $m_q$ blocks, and $c_q$ is the condition.
The learned adapter $B_q$ maps the prefix features to the input of the retained reward components, and $H_q$ applies those components to obtain the scalar score.
We use $s_\phi=V_{\mathrm p}$ to rank candidates and differentiate $a_\psi=V_{\mathrm a}$ with respect to $z_d$ to obtain the aesthetic guidance gradient.

\bfsection{Stitching for physics ranking}
The physics adapter maps diffusion features to V-JEPA~2 tokens.
The context branch predicts future features from the context tokens, and a frozen target branch extracts the corresponding features from the full temporal window.
The intermediate score $s_\phi$ is their cosine distance, averaged across windows.

We train the model on pairs of candidates at the same denoising step under the same conditioning.
Let $s_i=s_\phi(z_d^{(i)},\sigma_d,c)$ be the intermediate score for candidate $i$ and $y_i=S(x^{(i)})$ its terminal surprise.
We minimize
\begin{equation}
 \mathcal L_{\mathrm{rank}}=
 \frac{1}{|\mathcal P|}\sum_{(i,j)\in\mathcal P}
 \log\!\left(1+e^{-\delta_{ij}(s_i-s_j)/\tau_{\mathrm r}}\right),
 \label{eq:ranking_loss}
\end{equation}
where $\mathcal P$ contains candidate pairs with unequal terminal surprise,
$\delta_{ij}=\operatorname{sgn}(y_i-y_j)$, and $\tau_{\mathrm r}>0$ is a temperature.
The loss favors $s_i<s_j$ when $y_i<y_j$.

Our physics ranking surrogate differs from the value function used in StitchVM~\cite{go2026stitchvm}. StitchVM estimates the expected terminal reward $\mathbb{E}[R_{\mathrm p}(x)\!\mid\! z_d,\sigma_d,c]$ for a given noisy latent. However, we train $s_\phi$ with a pairwise objective that uses terminal surprise to supervise the relative ordering of candidates.
Thus, the distinction lies in the learning objective: StitchVM estimates an expected reward for each latent, whereas $s_\phi$ learns a relative ordering of candidates.

\bfsection{Stitching for aesthetic gradients}
The aesthetic adapter connects diffusion features to retained CLIP layers and the frozen aesthetic MLP.
We train the adapter and retained CLIP layers offline on noisy latents, using feature and score supervision from the original LAION aesthetic predictor applied to clean videos.
At inference, predicted frame scores are aggregated into $a_\psi$.
Differentiating this score through the reward suffix, adapter, and diffusion prefix yields \cref{eq:aesthetic_gradient}, without backpropagating through a complete sampling trajectory.
For each generator, we train separate physics and aesthetic interfaces using its own frozen prefix.
All interface parameters are fixed at inference.
Training configurations are provided in the supplement (\cref{sec:s_stitch}).

\section{Experiments}\label{sec:experiments}

% 1. Setup

\begin{table*}[t]
\caption{Main results on Wan2.2~\cite{wan2025wan} and Cosmos3-Nano~\cite{nvidia2026cosmos3} for four physical-video benchmarks. GPU-seconds per output are followed by speedup relative to Best-of-16. Bold marks the best scores. $^*$ omits aesthetic guidance.
``Stitch'' denotes reward stitching~\cite{go2026stitchvm}. }\label{tab:main_results}
\centering
\scriptsize
\setlength{\tabcolsep}{2.4pt}
\renewcommand{\arraystretch}{1.02}
\definecolor{grpbon}{RGB}{255,255,255}%   Best-of-N sampling and pool selection
\definecolor{grpsearch}{RGB}{255,255,255}% search with the stitched reader
\definecolor{grpguide}{RGB}{255,255,255}%  guidance baselines
\definecolor{grpbase}{RGB}{245,246,248}% key reference baseline
\definecolor{grpours}{RGB}{235,243,249}%   PALA
\resizebox{.96\textwidth}{!}{%
\begin{tabular}{@{}l*{8}{c}@{}}
\toprule
& \multicolumn{4}{c}{\textbf{Physics-IQ Verified}} & \multicolumn{4}{c}{\textbf{VideoPhy-1: PC pass rate (\%)}} \\
\cmidrule(lr){2-5}\cmidrule(lr){6-9}
& \multicolumn{2}{c}{Wan2.2} & \multicolumn{2}{c}{Cosmos3-Nano} & \multicolumn{2}{c}{Wan2.2} & \multicolumn{2}{c}{Cosmos3-Nano} \\
\cmidrule(lr){2-3}\cmidrule(lr){4-5}\cmidrule(lr){6-7}\cmidrule(lr){8-9}
\multicolumn{1}{c}{Method} & Result $\uparrow$ & GPU-s $\downarrow$ (speedup $\uparrow$) & Result $\uparrow$ & GPU-s $\downarrow$ (speedup $\uparrow$) & Result $\uparrow$ & GPU-s $\downarrow$ (speedup $\uparrow$) & Result $\uparrow$ & GPU-s $\downarrow$ (speedup $\uparrow$) \\
\midrule
\rowcolor{grpbon} Single sample ($N=1$) & 30.03 & 185 (16.03$\times$) & 32.06 & 222 (16.00$\times$) & 21.8 & 185 (16.03$\times$) & 17.7 & 222 (16.00$\times$) \\
\rowcolor{grpbase} Best-of-2 & 31.79 & 371 (7.99$\times$) & 33.58 & 444 (8.00$\times$) & 27.6 & 371 (7.99$\times$) & 19.8 & 444 (8.00$\times$) \\
\rowcolor{grpbase} Best-of-4 & 33.06 & 742 (4.00$\times$) & 34.74 & 888 (4.00$\times$) & 27.9 & 742 (4.00$\times$) & 21.2 & 888 (4.00$\times$) \\
\rowcolor{grpbase} Best-of-8 & 33.91 & 1483 (2.00$\times$) & 35.41 & 1776 (2.00$\times$) & 28.8 & 1483 (2.00$\times$) & 20.6 & 1776 (2.00$\times$) \\
\rowcolor{grpbase} Best-of-16 & 34.81 & 2966 (1.00$\times$) & 35.60 & 3552 (1.00$\times$) & 30.8 & 2966 (1.00$\times$) & 23.3 & 3552 (1.00$\times$) \\
\rowcolor{grpguide} WMReward~\cite{Yuan_2026_CVPR} & 34.99 & 14787 (0.20$\times$) & 35.80 & 17514 (0.20$\times$) & 31.1 & 14787 (0.20$\times$) & 23.0 & 17514 (0.20$\times$) \\
\rowcolor{grpbon} GeoPhy++~\cite{interno2026geophys} & 35.14 & 3076 (0.96$\times$) & 35.11 & 3662 (0.97$\times$) & 27.0 & 3076 (0.96$\times$) & 22.4 & 3662 (0.97$\times$) \\
\rowcolor{grpsearch} FKSteering~\cite{singhal2025general} $+$ Stitch & 35.34 & 1292 (2.30$\times$) & 37.14 & 1539 (2.31$\times$) & 27.9 & 1292 (2.30$\times$) & 25.0 & 1539 (2.31$\times$) \\
\rowcolor{grpsearch} Beam search~\cite{ma2025inference} $+$ Stitch & 35.62 & 1043 (2.84$\times$) & 36.47 & 1246 (2.85$\times$) & 27.3 & 1043 (2.84$\times$) & 25.3 & 1246 (2.85$\times$) \\
\rowcolor{grpguide} PhaseLock~\cite{han2026phaselock} & 33.24 & 191 (15.53$\times$) & 32.29 & 231 (15.38$\times$) & 25.0 & 191 (15.53$\times$) & 18.6 & 231 (15.38$\times$) \\
\rowcolor{grpours} $\text{PALA}_{16}^{*}$ & 36.63 & 1054 (2.81$\times$) & 37.11 & 1260 (2.82$\times$) & 29.7 & 1005 (2.95$\times$) & 23.8 & 1218 (2.92$\times$) \\
\rowcolor{grpours} $\text{PALA}_{16}$ & 36.09 & 1087 (2.73$\times$) & 36.79 & 1293 (2.75$\times$) & 28.8 & 1038 (2.86$\times$) & 21.8 & 1251 (2.84$\times$) \\
\rowcolor{grpours} $\text{PALA}_{24}^{*}$ & \textbf{37.12} & 1218 (2.44$\times$) & \textbf{37.97} & 1473 (2.41$\times$) & \textbf{32.6} & 1210 (2.45$\times$) & \textbf{26.5} & 1427 (2.49$\times$) \\
\rowcolor{grpours} $\text{PALA}_{24}$ & 37.07 & 1251 (2.37$\times$) & 37.23 & 1506 (2.36$\times$) & 30.5 & 1243 (2.39$\times$) & 24.4 & 1460 (2.43$\times$) \\
\midrule[\heavyrulewidth]
& \multicolumn{4}{c}{\textbf{VideoPhy-2: PC pass rate (\%)}} & \multicolumn{4}{c}{\textbf{Morpheus: dynamical/invariance}} \\
\cmidrule(lr){2-5}\cmidrule(lr){6-9}
& \multicolumn{2}{c}{Wan2.2} & \multicolumn{2}{c}{Cosmos3-Nano} & \multicolumn{2}{c}{Wan2.2} & \multicolumn{2}{c}{Cosmos3-Nano} \\
\cmidrule(lr){2-3}\cmidrule(lr){4-5}\cmidrule(lr){6-7}\cmidrule(lr){8-9}
\multicolumn{1}{c}{Method} & Result $\uparrow$ & GPU-s $\downarrow$ (speedup $\uparrow$) & Result $\uparrow$ & GPU-s $\downarrow$ (speedup $\uparrow$) & Result $\uparrow$ & GPU-s $\downarrow$ (speedup $\uparrow$) & Result $\uparrow$ & GPU-s $\downarrow$ (speedup $\uparrow$) \\
\midrule
\rowcolor{grpbon} Single sample ($N=1$) & 60.0 & 185 (16.03$\times$) & 53.7 & 222 (16.00$\times$) & .660/.665 & 185 (16.03$\times$) & .585/.667 & 222 (16.00$\times$) \\
\rowcolor{grpbase} Best-of-2 & 61.3 & 371 (7.99$\times$) & 55.2 & 444 (8.00$\times$) & \textbf{.720}/.683 & 371 (7.99$\times$) & .577/.733 & 444 (8.00$\times$) \\
\rowcolor{grpbase} Best-of-4 & 61.7 & 742 (4.00$\times$) & 54.2 & 888 (4.00$\times$) & .691/.717 & 742 (4.00$\times$) & .517/.735 & 888 (4.00$\times$) \\
\rowcolor{grpbase} Best-of-8 & 63.0 & 1483 (2.00$\times$) & 56.7 & 1776 (2.00$\times$) & .672/.722 & 1483 (2.00$\times$) & .540/.768 & 1776 (2.00$\times$) \\
\rowcolor{grpbase} Best-of-16 & 64.5 & 2966 (1.00$\times$) & 57.3 & 3552 (1.00$\times$) & .631/.743 & 2966 (1.00$\times$) & .522/\textbf{.769} & 3552 (1.00$\times$) \\
\rowcolor{grpguide} WMReward~\cite{Yuan_2026_CVPR} & 64.0 & 14787 (0.20$\times$) & 57.8 & 17514 (0.20$\times$) & .660/.741 & 14787 (0.20$\times$) & .531/.763 & 17514 (0.20$\times$) \\
\rowcolor{grpbon} GeoPhy++~\cite{interno2026geophys} & 62.7 & 3076 (0.96$\times$) & 58.8 & 3662 (0.97$\times$) & .604/.747 & 3076 (0.96$\times$) & .511/.695 & 3662 (0.97$\times$) \\
\rowcolor{grpsearch} FKSteering~\cite{singhal2025general} $+$ Stitch & 64.2 & 1292 (2.30$\times$) & 56.8 & 1539 (2.31$\times$) & .679/\textbf{.748} & 1292 (2.30$\times$) & \textbf{.644}/.760 & 1539 (2.31$\times$) \\
\rowcolor{grpsearch} Beam search~\cite{ma2025inference} $+$ Stitch & 62.5 & 1043 (2.84$\times$) & 57.3 & 1246 (2.85$\times$) & .716/.731 & 1043 (2.84$\times$) & .586/.768 & 1246 (2.85$\times$) \\
\rowcolor{grpguide} PhaseLock~\cite{han2026phaselock} & 60.2 & 191 (15.53$\times$) & 52.8 & 231 (15.38$\times$) & .685/.662 & 191 (15.53$\times$) & .609/.695 & 231 (15.38$\times$) \\
\rowcolor{grpours} $\text{PALA}_{16}^{*}$ & 64.3 & 1007 (2.95$\times$) & 58.7 & 1224 (2.90$\times$) & .607/.737 & 1058 (2.80$\times$) & .553/.736 & 1238 (2.87$\times$) \\
\rowcolor{grpours} $\text{PALA}_{16}$ & 62.8 & 1040 (2.85$\times$) & 58.3 & 1257 (2.83$\times$) & .648/\textbf{.748} & 1091 (2.72$\times$) & .563/.746 & 1271 (2.80$\times$) \\
\rowcolor{grpours} $\text{PALA}_{24}^{*}$ & \textbf{65.2} & 1211 (2.45$\times$) & \textbf{59.0} & 1449 (2.45$\times$) & .678/.742 & 1288 (2.30$\times$) & .525/.751 & 1387 (2.56$\times$) \\
\rowcolor{grpours} $\text{PALA}_{24}$ & 62.2 & 1244 (2.38$\times$) & 58.2 & 1482 (2.40$\times$) & .700/\textbf{.748} & 1320 (2.25$\times$) & .547/.749 & 1420 (2.50$\times$) \\
\bottomrule
\end{tabular}}
\end{table*}

\subsection{Setup}\label{sec:setup}
\label{sec:compute}
\bfsection{Models and configuration}
We evaluate PALA on text-to-video (T2V) and image-to-video (I2V) generation, depending on the benchmark.
Wan2.2-TI2V-5B~\cite{wan2025wan} and Cosmos3-Nano~\cite{nvidia2026cosmos3} generate $704\times1280$ videos with 121 frames and 50 UniPC steps~\cite{zhao2023unipc}.
We denote the full method with $N$ initial candidates by $\text{PALA}_N$, and its variant without aesthetic guidance by $\text{PALA}_N^{*}$.
Unless stated otherwise, $N=16$ or $24$ and $K=8$.
Using zero-based step indices, the first and second pruning decisions occur at $d_1\in\{4,\ldots,9\}$ and $d_2\in\{14,19,24,29\}$, respectively.
Aesthetic guidance is fixed to steps 30--49, regardless of when the final candidate is selected.
Settings are shared across generators and benchmarks. Hyperparameter settings and details are provided in the supplement (\cref{sec:s_pruning,sec:s_guidance}).

\bfsection{Physical benchmarks}
We evaluate physical plausibility on four benchmarks.
Physics-IQ Verified~\cite{motamed2026physicsiq,raedsch2026physicsiqverified} contains $66\times3=198$ image-to-video units.
VideoPhy-1/2~\cite{bansal2025videophy,bansal2025videophy2} report Physical Commonsense (PC) pass rates over 344/600 T2V prompts, respectively; Morpheus~\cite{tragoudaras2026morpheus} measures dynamical and invariance scores over 16 I2V experiments with four repetitions each.
We use released evaluation protocols and shared initial-noise seeds across methods.

\bfsection{Aesthetic metrics}
We report LAION~\cite{schuhmann2022aesthetic}, NIMA and NIMA-VGG~\cite{talebi2018nima}, MUSIQ-AVA~\cite{ke2021musiq}, LIQE~\cite{zhang2023liqe}, and DBCNN~\cite{zhang2018blind}; higher is better for all six.
Only LAION supplies gradient guidance for $\text{PALA}_N$.
To measure guidance gains, we compare each evaluator's mean score with matched $\text{PALA}_{24}^{*}$ outputs, then average the six percentage changes. 
For comparisons across methods, \cref{tab:baseline_aesthetics} instead uses the single-sample ($N=1$) baseline. 

\bfsection{Baselines and compute}
We compare with Best-of-$N$ ($N=2,4,8,16$), WMReward~\cite{Yuan_2026_CVPR}, GeoPhy++~\cite{interno2026geophys}, FKSteering~\cite{singhal2025general}, Beam search~\cite{ma2025inference}, and PhaseLock~\cite{han2026phaselock}.
Best-of-$N$ selects by surprise; GeoPhy++ changes the final selector, and WMReward adds surprise-gradient guidance to Best-of-16.
FKSteering and Beam search use PALA's stitched physics model $s_\phi$.
GPU-seconds per output on an NVIDIA GH200 include denoising, reward evaluation, decoding, and guidance.
Training details, baseline configurations, and cost accounting are in the supplement (\cref{sec:s_stitch,sec:s_baselines,sec:s_cost}).
\begin{figure*}[t]
\centering
\includegraphics[width=\textwidth]{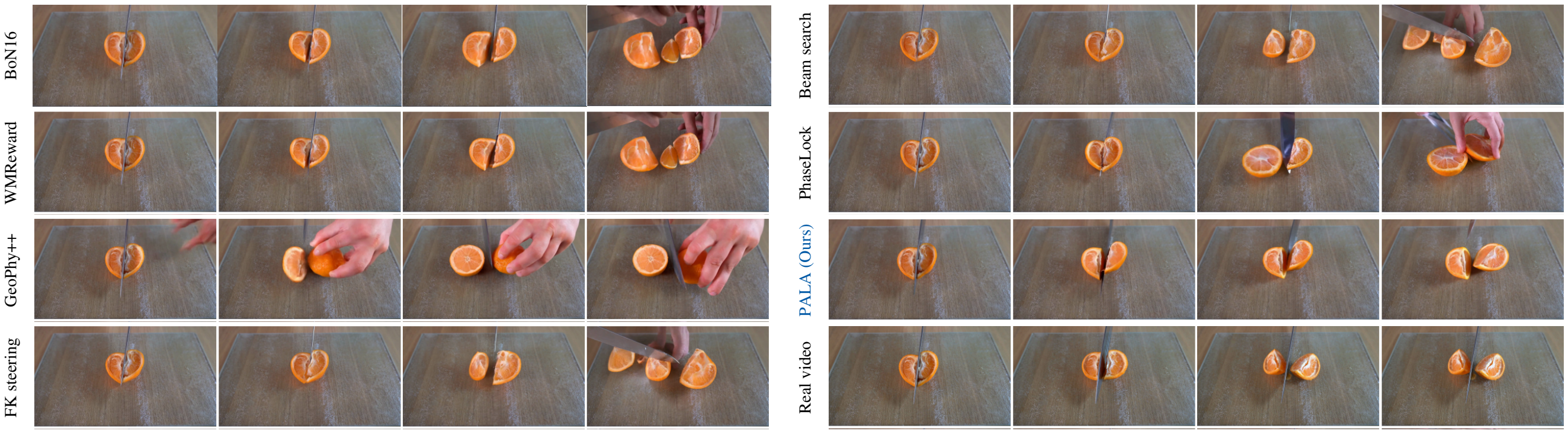}
\caption{Qualitative comparison on Physics-IQ cut-orange (center view). 
}
\label{fig:qualitative}
\end{figure*}

\subsection{Main results}\label{sec:main_results}

\bfsection{Physical quality}
To assess the effectiveness and efficiency of physics-based selection, we first evaluate $\text{PALA}_{24}^{*}$ without aesthetic guidance.
It achieves the highest reported Physics-IQ and VideoPhy-1/2 scores for both generators (\cref{tab:main_results}).
On Physics-IQ, it exceeds Best-of-16 by ${>}2.3$ points on Wan2.2 and Cosmos3-Nano, while running ${\sim}2.4\times$ faster.
These results support reallocating compute to a larger candidate pool while stopping unpromising trajectories early. 

With late aesthetic guidance, full $\text{PALA}_{24}$ retains a 2.26/1.63-point Physics-IQ advantage over Best-of-16 at ${\sim}2.4\times$ speedup.
It also exceeds Best-of-16 on Cosmos3-Nano VideoPhy-1/2 at $\geq$2.40$\times$ speedup, and on Morpheus dynamical scores at ${>}2.2\times$ speedup for Wan2.2/Cosmos3-Nano.
In the cut-orange example (\cref{fig:qualitative}), PALA preserves the two cut halves and their separation, more closely matching the real video than several baselines. 

\bfsection{Aesthetic quality}
We next test whether aesthetic refinement adds value beyond physics-based selection and whether its benefits extend beyond the guidance reward (see \cref{tab:baseline_aesthetics}).
While $\text{PALA}_{24}^{*}$ does not consistently outperform the baselines in aesthetic quality, full $\text{PALA}_{24}$ achieves the largest mean gain in \cref{tab:baseline_aesthetics}, exceeding both its physics-only variant and the other reported methods across both generators and all four benchmarks. 
Although aesthetic guidance relies solely on LAION gradients, it improves scores across all six aesthetic metrics relative to matched $\text{PALA}_{24}^{*}$ outputs in all eight model-benchmark pairs; see the supplement (\cref{sec:s_metrics}). Thus, the additional appearance gains are recognized beyond the directly optimized reward.

\begin{table}[t]
\caption{Mean aesthetic percentage change over six evaluators relative to the single sample ($N=1$), using matched prompts. P-IQ: Physics-IQ; VP: VideoPhy; FK: FKSteering; S: stitching.}
\label{tab:baseline_aesthetics}
\centering\footnotesize
\setlength{\tabcolsep}{2pt}
\renewcommand{\arraystretch}{1.02}
\definecolor{grpours}{RGB}{235,243,249}% PALA, matching the main-results table
\resizebox{\linewidth}{!}{%
\begin{tabular}{@{}lcccccccc@{}}
\toprule
& \multicolumn{4}{c}{\textbf{Wan2.2}} & \multicolumn{4}{c}{\textbf{Cosmos3-Nano}} \\
\cmidrule(lr){2-5}\cmidrule(lr){6-9}
\multicolumn{1}{c}{Method} & P-IQ & VP-1 & VP-2 & Morph. & P-IQ & VP-1 & VP-2 & Morph. \\
\midrule
BoN-8 & $+0.3$ & $-1.2$ & $-2.1$ & $+0.1$ & $+0.6$ & $+0.1$ & $+2.3$ & $-0.1$ \\
BoN-16 & $+0.4$ & $+1.4$ & $+0.8$ & $-0.6$ & $+0.5$ & $+2.2$ & $+4.1$ & $+0.3$ \\
WMReward~\cite{Yuan_2026_CVPR} & $+0.6$ & $+1.3$ & $+0.4$ & $-0.4$ & $+0.5$ & $+1.8$ & $+3.6$ & $+0.0$ \\
GeoPhy++~\cite{interno2026geophys} & $+0.6$ & $+1.3$ & $-0.3$ & $+0.7$ & $+0.9$ & $+3.0$ & $+3.8$ & $+0.3$ \\
FK~\cite{singhal2025general} $+$ S & $+0.7$ & $+1.0$ & $-0.3$ & $-0.2$ & $+1.5$ & $+2.7$ & $+4.0$ & $+0.4$ \\
Beam~\cite{ma2025inference} $+$ S & $+0.5$ & $+1.1$ & $+0.1$ & $+0.1$ & $+1.6$ & $+3.2$ & $+4.4$ & $+0.5$ \\
PhaseLock~\cite{han2026phaselock} & $-0.1$ & $-2.8$ & $-6.4$ & $+0.1$ & $-0.4$ & $-1.7$ & $-0.9$ & $+0.1$ \\
\midrule
\rowcolor{grpours} $\text{PALA}_{24}^{*}$ & $+1.0$ & $+4.8$ & $+0.8$ & $+0.1$ & $+1.9$ & $+5.7$ & $+6.7$ & $+0.8$ \\
\rowcolor{grpours} $\text{PALA}_{24}$ & $\mathbf{+3.3}$ & $\mathbf{+8.8}$ & $\mathbf{+4.3}$ & $\mathbf{+2.6}$ & $\mathbf{+4.0}$ & $\mathbf{+9.6}$ & $\mathbf{+9.9}$ & $\mathbf{+2.9}$ \\
\bottomrule
\end{tabular}}
\end{table}

\begin{figure}[t]
\centering
\includegraphics[width=\linewidth]{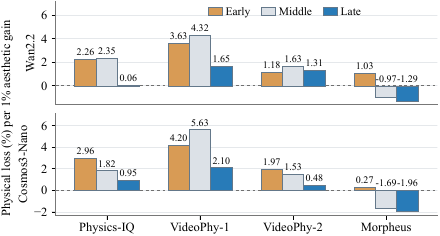}
\caption{
Physical cost per unit aesthetic gain across guidance windows.
Bars show the percentage physical-score loss per 1\% mean gain across six aesthetic evaluators, relative to $\text{PALA}_{24}^{*}$.
Lower is better; negative values indicate physical improvement.
Each window contains 20 updates: early (0--19), middle (15--34), or late (30--49).
Late guidance gives the lowest cost in seven of \mbox{eight model-benchmark pairs.}}
\label{fig:guidance_window}
\end{figure}

\begin{figure}[t]
\centering
\includegraphics[width=\linewidth]{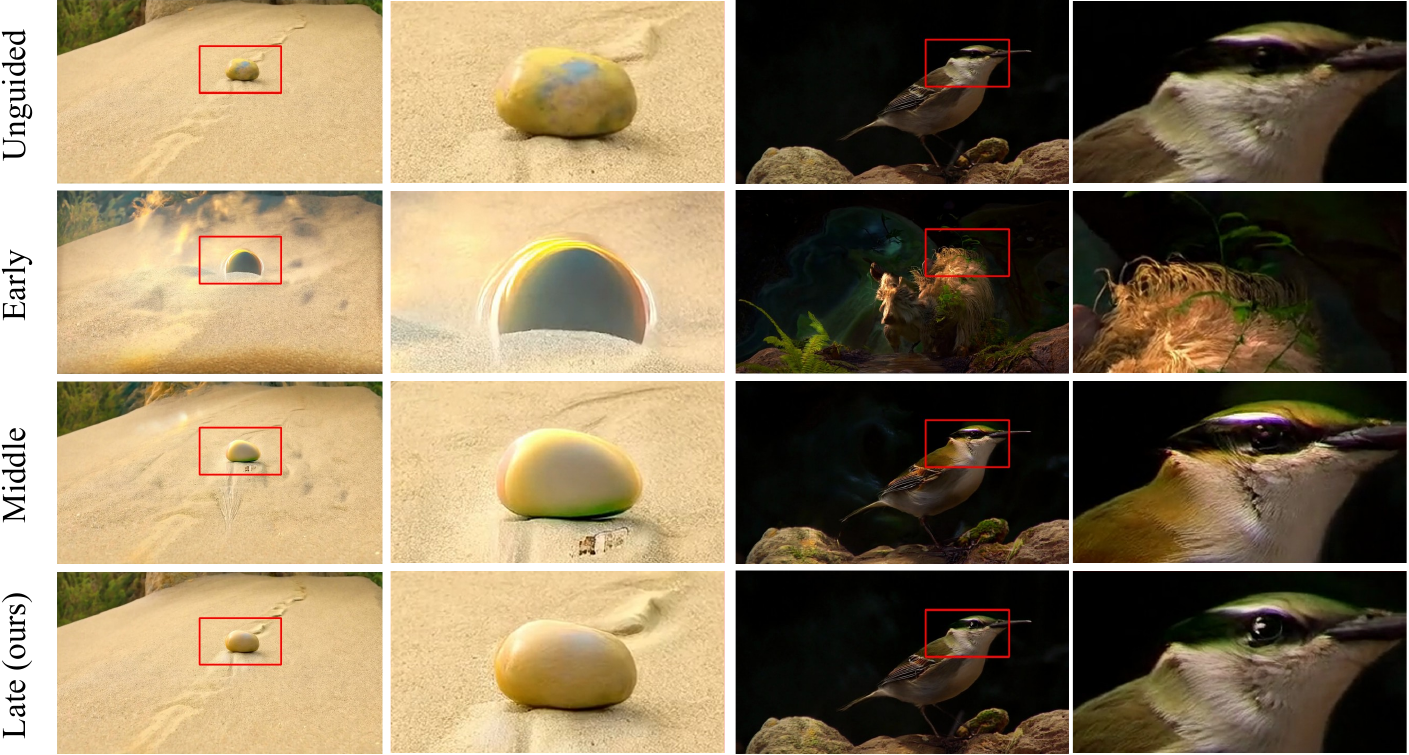}
\caption{Guidance timing: unguided, early, middle, and late. }
\label{fig:window_examples}
\end{figure}

\bfsection{Guidance timing}
We then ask when aesthetic guidance best balances appearance gains with physical plausibility.
We apply 20 updates in early (0--19), middle (15--34), or late (30--49) windows, using the same selected seed and conditioning as the matched $\text{PALA}_{24}^{*}$ video.
Earlier guidance yields larger aesthetic gains but greater physical-score losses.
Late guidance incurs the lowest physical loss per unit aesthetic gain in seven of eight model-benchmark pairs (\cref{fig:guidance_window}). 
On both generators, late guidance largely preserves Physics-IQ performance, whereas early guidance causes a much larger decline.
The visual examples in \cref{fig:window_examples} also show that earlier updates can alter object shape and scene content, whereas late updates preserve structure more closely while refining color and detail.
These results support late refinement as a way to improve appearance while retaining more of the physical gains from selection.

\begin{table}[t]
\caption{Reward stitching ablation on Wan2.2 Physics-IQ.
Quality $\Delta$ is relative to $\text{PALA}_{24}^{*}$: (a) Physics-IQ points; (b) paired percentage gains for LAION and the other five-metric average.
}
\label{tab:reward_efficiency}
\centering\footnotesize
\setlength{\tabcolsep}{2pt}
\resizebox{\linewidth}{!}{%
\begin{tabular}{@{}lcccc@{}}
\toprule
\multicolumn{1}{c}{Reward call} & Quality $\Delta$ & {Time (s)}
& Speedup & {Memory (GiB)} \\
\midrule
\multicolumn{5}{@{}l}{\textit{(a) Physics scoring}} \\
Stitch & -- & 2.0 & $11.0\times$ & 5.1 \\
Decode + V-JEPA~2 & $-0.98$ & 21.6 & $1.0\times$ & 10.5 \\
\midrule
\multicolumn{5}{@{}l}{\textit{(b) Aesthetic update}} \\
Stitch & $\{+2.94\%,\,+2.00\%\}$ & 1.6 & $75.7\times$ & 10.1 \\
Decode + LAION & $\{+5.14\%,\,+0.26\%\}$ & 120.3 & $1.0\times$ & 21.8 \\
\bottomrule
\end{tabular}}
\end{table}

\subsection{Ablation studies}\label{sec:ablations}
\bfsection{Candidates and survivors}
We test how exploration breadth ($N$), retained alternatives ($K$), and pruning time affect physical quality and computation.
On Wan2.2 Physics-IQ without aesthetic guidance, we evaluate $N\in\{8,16,24\}$ and $K\in\{1,2,4,8\}$.
Increasing $N$ from 8 to 24 at $K=8$ raises the score from 35.16 to 37.12; at $N=24$, immediately reducing to $K=1$ yields 33.73.
Broader exploration and retaining alternatives until the second selection thus improve quality at the cost of more candidate computation.
Separately, adaptive pruning reduces GPU time relative to pruning at the fixed deadlines, with comparable Physics-IQ scores. 
The full grid and pruning comparison are in the supplement (\cref{sec:s_pruning_ablations}).

\bfsection{Stitched \vs decoded rewards}
To assess reward stitching, we compare its cost, memory use, and resulting video quality with rewards evaluated after video decoding.
With candidate seeds and selection steps fixed, stitching improves the final Physics-IQ score by 0.98 points (\cref{tab:reward_efficiency}).
For aesthetic guidance, it yields larger average gains across the five evaluators not used for guidance, despite a smaller LAION gain, indicating better transfer beyond the optimized reward.
The per-call speedup is 11$\times$ for physics scoring and reaches 76$\times$ for aesthetic updates, including backpropagation.
Both reward interfaces also roughly halve additional peak memory.
These results demonstrate that reward stitching substantially reduces computational and memory costs across both alignment stages while maintaining overall generation quality.
Additional ablations are in the supplement (\cref{sec:s_stitch_ablations}).

\bfsection{Guidance direction and strength}
Having fixed the late window, we test whether improvements depend on the reward-gradient direction and how update strength affects the physical-aesthetic balance.
On Wan2.2 Physics-IQ, we vary strength and its distribution across the window, and compare aesthetic gradients with random directions under otherwise identical settings.
Random directions yield approximately zero LAION gain, versus $+3.9\%$ for aesthetic gradients, supporting the importance of reward-directed updates.
Stronger updates raise LAION scores but lower physical scores, with most deterioration concentrated in three near-static scenes among the 66 scenes; ramping or boosting updates near the end does not eliminate this cost.
Details are provided in the supplement (\cref{sec:s_late_ablations}).

\subsection{Spectral analysis}\label{sec:spectral}
To test the rationale for PALA's staged design, we ask when layout, motion, and fine appearance emerge during denoising and which properties respond most to late guidance.
We apply a spatiotemporal Fourier transform to the video latents and use three frequency bands as proxies for these properties.

\begin{figure}[!tbp]
\vspace{-0.5em}
\centering
\includegraphics[width=\linewidth]{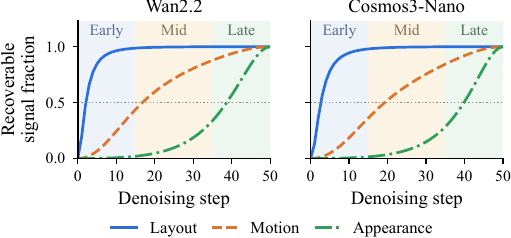}
\caption{Estimated recoverable fractions from unguided VideoPhy-1 latent spectra for both generators.}
\label{fig:spectral_commitment}
\end{figure}

\bfsection[?]{When do signals become accessible}
To estimate when each component becomes distinguishable from noise, we combine unguided latent spectra with the sampling noise schedule.
We estimate the recoverable signal fraction at each frequency and average within each band, weighting by clean-signal power.
Both generators show the same ordering: layout first, then motion-related content, then fine appearance (\cref{fig:spectral_commitment}).
This ordering is consistent with selecting based on physics outcomes before resolving fine-scale appearance.
The estimator and frequency definitions are detailed in the supplement (\cref{sec:s_spectral}).

\begin{figure}[!tbp]
\vspace{-0.5em}
\centering
\includegraphics[width=\linewidth]{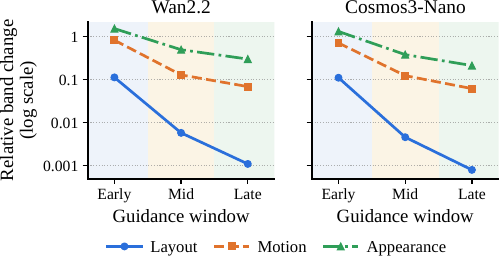}
\caption{Relative band changes under early, middle, and late aesthetic guidance on VideoPhy-1, normalized by matched unguided band energy. Lower values indicate smaller perturbations.}
\label{fig:bandchange}
\end{figure}

\bfsection[?]{Which components does guidance change}
To test whether late guidance concentrates its edits on appearance, we compare guided and unguided videos for all 344 VideoPhy-1 prompts per generator, with matched conditioning and selected seeds.
We use the windows in \cref{fig:guidance_window}, encode the completed videos, and measure the Fourier energy of their difference within each band, normalized by the unguided band energy. Lower values indicate smaller relative changes induced by guidance in that band.
All three bands change less under later guidance (\cref{fig:bandchange}).
From early to late guidance, motion changes drop twelvefold, versus five- to sixfold for fine appearance; late layout changes are near 0.001 for both generators.
Late guidance thus continues to alter fine appearance while barely perturbing the established layout and motion, supporting its use after physics-based trajectory selection.
Details are in the supplement (\cref{sec:s_spectral}).

\section{Conclusion}\label{sec:conclusion}
We presented PALA, an inference-time framework that reallocates compute between early physics-guided trajectory selection and late aesthetic refinement.
Adaptive pruning enables broader exploration without completing every candidate, while reward stitching accelerates both ranking and gradient guidance directly on noisy latents with a frozen generator.
Experiments on Wan2.2 and Cosmos3-Nano demonstrate improved physics-aesthetics-compute trade-offs.
Trajectory-splitting and spectral analyses support the staged design: selecting physical outcomes before detailed appearance is fully resolved, then refining aesthetics with less disruption to structure and motion.

{
    \small
    \bibliographystyle{ieeenat_fullname}
    \bibliography{main}
}

% Supplementary
\clearpage
\appendix
\clearpage

% Preserve the supplement's S-prefixed numbering.
\setcounter{section}{0}
\setcounter{subsection}{0}
\setcounter{table}{0}
\setcounter{figure}{0}
\setcounter{equation}{0}
\setcounter{algorithm}{0}
\renewcommand{\thesection}{S\arabic{section}}
\renewcommand{\thetable}{S\arabic{table}}
\renewcommand{\thefigure}{S\arabic{figure}}
\renewcommand{\theequation}{S\arabic{equation}}
\renewcommand{\thealgorithm}{S\arabic{algorithm}}
\renewcommand{\theHsection}{supp.\arabic{section}}
\renewcommand{\theHtable}{supp.\arabic{table}}
\renewcommand{\theHfigure}{supp.\arabic{figure}}
\renewcommand{\theHequation}{supp.\arabic{equation}}
\crefalias{section}{section}

\maketitlesupplementary

\begin{abstract}
    This document supplements our paper ``Physics First, Aesthetics Later: Efficient Inference-Time Reward Alignment for Video Generation''.
    The videos available on our project page are introduced in \cref{sec:s_videos}. The rest of this document is organized as follows:\\
    ($\mathit{\uppercase\expandafter{\romannumeral 1}}$) \cref{sec:s_glass} gives the protocols for the motivation experiments, including GLASS branching and step compression (main paper, \cref{sec:motivation}).\\
    ($\mathit{\uppercase\expandafter{\romannumeral 2}}$) \cref{sec:s_pruning,sec:s_guidance,sec:s_stitch} specify the pruning rule, late guidance update, and training of the stitched interfaces (\cref{sec:selection,sec:guidance,sec:rewards}).\\
    ($\mathit{\uppercase\expandafter{\romannumeral 3}}$) \cref{sec:s_baselines,sec:s_cost} describe the baseline configurations and the GPU-second accounting (\cref{sec:setup}).\\
    ($\mathit{\uppercase\expandafter{\romannumeral 4}}$) \cref{sec:s_metrics} reports sub-metrics and per-evaluator results for every method in the main results (\cref{sec:main_results}).\\
    ($\mathit{\uppercase\expandafter{\romannumeral 5}}$) \cref{sec:s_ablations} gives the full ablations (\cref{sec:ablations}), \cref{sec:s_spectral} the spectral estimator and band definitions (\cref{sec:spectral}), and \cref{sec:s_visuals} additional qualitative comparisons.\\
    Section, equation, figure, and table numbers without the prefix S refer to the main paper.
\end{abstract}

\section{Videos on the project page}\label{sec:s_videos}

An overview of PALA and dynamic comparisons of generated videos are available on our project page at {\urlstyle{same}\url{https://pala-video.github.io}}.
The overview presents PALA's motivation, method, experiments, and conclusions; the comparisons illustrate motion, interactions, and appearance in the generated videos.
We encourage readers to view these videos.

\section{Protocols for the motivation experiments}\label{sec:s_glass}

\subsection{GLASS branching}

\bfsection{Branching protocol}
For the GLASS experiment in \cref{fig:glass_commitment} of the main paper, we generate a parent trajectory for each Physics-IQ scene with the deployed 50-step UniPC schedule~\cite{zhao2023unipc}.
At branch step $d\in\{5,10,15,20,25,30,35,40,45\}$, four children are drawn from the parent's latent with one stochastic GLASS transition~\cite{holderrieth2026glass} from noise level $\sigma_d$ to $\sigma_{d+1}$, using correlation $\rho=0$ and four inner ODE steps with the same classifier-free guidance scale (5.0) as sampling.
Each child is then completed deterministically under the same conditioning.
The independent reference consists of 16 videos of the same scene and view generated from independent initial noise.

\bfsection{Spread measures}
For each measure, we divide the mean pairwise difference among the four children ($\binom{4}{2}=6$ pairs) by the corresponding mean across independent-seed videos.
A ratio of 1 indicates variation comparable to independent generations; 0 indicates no difference under that measure.\\
\emph{(i) Structure and texture}: frames are compared at half resolution. For structure, we compare the low-pass frames $P_{\mathrm L}x$, where $P_{\mathrm L}$ is a Gaussian filter with $\sigma=3$ pixels; for texture, we compare the high-frequency residuals $P_{\mathrm H}x=x-P_{\mathrm L}x$. The distance between two videos is the \mbox{mean absolute difference.}\\
\emph{(ii) Local LAION}: we sample every eighth frame from the last 120 frames (15 frames in total).
The LAION predictor scores local patches in each sampled frame; the distance between two videos is the mean absolute score difference over corresponding frames and patches.\\
\emph{(iii) Physics-IQ}: the distance between two videos is the absolute difference between their Physics-IQ scores.
\subsection{Stage-wise step compression}

\bfsection{Schedules}
The reference is the deployed 50-step UniPC schedule~\cite{zhao2023unipc} (shift 5.0).
Each compressed schedule replaces a 15-step window with two updates over the same noise interval, retaining the window's first step and a step near its midpoint.
The early window (steps 0--14) retains steps 0 and 8; the middle window (15--29) retains 15 and 23; and the late window (35--49) retains 35 and 43.
The remaining steps are unchanged, and each schedule ends at zero noise.
All three compressed schedules contain $50-15+2=37$ steps.
Setting the timesteps rebuilds the solver's multistep history for the shortened schedule.
Initial noise, conditioning frame, and prompt are identical across the four schedules of a scene.

\bfsection{Evaluation metrics}
For each of the $n=66$ scenes per generator, let $x_i^{\mathrm{full}}$ be the full-schedule reference and $x_i^w$ its matched video with window $w$ compressed.
We compare these videos using three metrics.

\noindent\emph{(i) Motion.}
Let $E(x)$ denote the optical-flow energy of video $x$, estimated with Farneb\"ack flow~\cite{farneback2003two} on every fourth frame.
We normalize each scene's flow energy by its reference value and then average across scenes:
\begin{equation}
M_w=\frac{1}{n}\sum_{i=1}^{n}
\frac{E(x_i^w)}{E(x_i^{\mathrm{full}})}.
\label{eq:s_compression_motion}
\end{equation}

\noindent\emph{(ii) Structure $\Delta$.}
Using the Gaussian low-pass filter $P_{\mathrm L}$ defined above, we compute the mean absolute difference between corresponding frames and pixels:
\begin{equation}
\Delta_i(w)=\operatorname{mean}_{t,p}
\left|(P_{\mathrm L}x_i^w)_{t,p}-(P_{\mathrm L}x_i^{\mathrm{full}})_{t,p}\right|.
\label{eq:s_compression_structure}
\end{equation}
Here $t$ and $p$ index frames and pixels.
This difference is measured in gray levels; zero indicates identical low-pass videos, and larger values indicate stronger changes \mbox{in coarse structure.}

\noindent\emph{(iii) Flicker.}
We identify static pixels from the reference video: their mean low-pass frame-to-frame change is below 0.5 gray levels.
Using the same static-pixel mask for both videos, we measure the mean frame-to-frame change of the high-pass residual $P_{\mathrm H}x=x-P_{\mathrm L}x$ and divide the compressed-video value by the reference value.
A ratio above 1 indicates increased flicker.

\bfsection{Results}
Early compression reduces mean relative flow energy by 40\% on Wan2.2 and 29\% on Cosmos3-Nano, with much larger coarse-structure differences than middle or late compression (\cref{tab:s_compression}).
Late compression increases texture flicker by 26\% on both generators.
These measurements complement GLASS: early computation has a greater effect on motion and coarse structure, while late computation primarily affects fine texture and visual detail.

\begin{table}[!t]
\caption{Stage-wise step compression on 66 Physics-IQ scenes per generator, supplementing \cref{sec:motivation} of the main paper. Each 15-step window is replaced by two updates, leaving 37 steps in total. Motion and flicker are ratios to the full-schedule reference, with 1 indicating equal metric values. Structure $\Delta$ is measured in gray levels, with 0 indicating identical low-pass videos.}
\label{tab:s_compression}
\centering\small
\setlength{\tabcolsep}{3pt}
\resizebox{\columnwidth}{!}{%
\begin{tabular}{ccccccc}
\toprule
 & \multicolumn{3}{c}{Wan2.2} & \multicolumn{3}{c}{Cosmos3-Nano} \\
\cmidrule(lr){2-4}\cmidrule(lr){5-7}
Window & Motion & Struct.\,$\Delta$ & Flicker & Motion & Struct.\,$\Delta$ & Flicker \\
\midrule
Early (0--14) & $0.60\times$ & 10.3 & $0.99\times$ & $0.71\times$ & 5.3 & $0.92\times$ \\
Middle (15--29) & $1.01\times$ & 1.1 & $1.00\times$ & $1.01\times$ & 1.2 & $1.01\times$ \\
Late (35--49) & $1.17\times$ & 1.1 & $1.26\times$ & $1.19\times$ & 1.2 & $1.26\times$ \\
\bottomrule
\end{tabular}}
\end{table}

\section{Pruning rule specification}\label{sec:s_pruning}

\bfsection{Physics scoring}
The stitched physics score $s_d^{(i)}$ evaluates candidate $i$ on the latent entering denoising step $d$ (main paper, \cref{eq:physics_readout}).
Lower is better.
Rank stability $\kappa(a,b)$ is computed over candidate pairs that are untied in both evaluations (main paper, \cref{eq:rank_stability}) and is set to 1 when no such pair exists.\looseness=-1

\bfsection{Rule}
\cref{alg:s_pruning} gives the complete rule.
For the first decision, we score all $N$ candidates at consecutive steps from step 3 onward and commit at the first step $d\in\{4,\ldots,9\}$ at which the set of the three best candidates matches that at step $d-1$ and $\kappa\ge\tau_1=0.7$; step 9 is the deadline.
The $K$ candidates with the lowest scores at the decision step survive.
For the second decision, we score the survivors every five steps, at $\{9,14,19,24,29\}$, and commit at the first step after 9 where the best candidate is unchanged and $\kappa\ge\tau_2=0.95$; step 29 is the deadline.
The survivor with the lowest score is completed.
Late guidance starts at step 30, after the latest possible commit.
$\mathrm{PALA}_{24}^{*}$ and $\mathrm{PALA}_{16}^{*}$ use the same rule with $K=8$ and $N=24$ or $16$, respectively.
The thresholds, scoring steps, and deadlines are shared by both generators and all benchmarks.

\begin{algorithm}[t]
\caption{PALA adaptive pruning ($N\to K\to1$).}
\label{alg:s_pruning}
\small
\algrenewcommand{\algorithmicrequire}{\textbf{Input:}}
\algrenewcommand{\algorithmicensure}{\textbf{Output:}}
\begin{algorithmic}[1]
\Require conditioning $c$; $N\in\{16,24\}$, $K=8$; $\tau_1=0.7$, $\tau_2=0.95$
\Ensure selected video $x$
\State start $N$ trajectories from independent noise; run each to step 4
\State compute $s_3^{(i)}, s_4^{(i)}$ for all $i$; $d\gets4$
\While{$d<9$ \textbf{and not} [$\mathrm{top3}(s_{d-1})=\mathrm{top3}(s_d)$ \textbf{and} $\kappa(s_{d-1},s_d)\ge\tau_1$]}
  \State advance all candidates one step; $d\gets d+1$; compute $s_d^{(i)}$
\EndWhile
\State $d_1\gets d$; $\mathcal A\gets$ the $K$ candidates with lowest $s_{d_1}$
\State advance $\mathcal A$ to step 9 and compute $s_9^{(i)}$ \Comment{if $d_1<9$}
\For{$d\in(14,19,24,29)$}
  \State advance $\mathcal A$ to step $d$; compute $s_d^{(i)}$, $i\in\mathcal A$
  \If{$d=29$ \textbf{or} [$\arg\min s_{d-5}=\arg\min s_d$ \textbf{and} $\kappa(s_{d-5},s_d)\ge\tau_2$]}
    \State $d_2\gets d$; \textbf{break}
  \EndIf
\EndFor
\State $i^\star\gets\arg\min_{i\in\mathcal A}s_{d_2}^{(i)}$
\State complete $i^\star$ to step 50 (optional late guidance at steps 30--49)
\State $x\gets\mathcal D(z_{50}^{(i^\star)})$ \Comment{decode once}
\end{algorithmic}
\end{algorithm}

\begin{figure}[!t]
\centering
\includegraphics[width=\columnwidth]{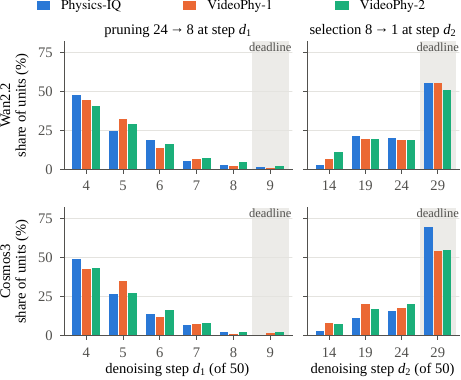}
\caption{Empirical decision-step distributions for Wan2.2 and Cosmos3-Nano across three benchmarks. Left: pruning from 24 candidates to 8 at step $d_1$. Right: selection from 8 candidates to 1 at step $d_2$. Bars report the percentage of evaluation units; shaded regions mark the decision deadlines.}
\label{fig:s_decision_steps}
\end{figure}

\bfsection{Decision steps in practice}
Under the adaptive pruning rule in \cref{sec:selection} of the main paper, most first decisions occur at steps 4--6 across both generators and three benchmarks, whereas the second decision most often reaches the deadline at step 29 (\cref{fig:s_decision_steps}).
This reduces the candidate pool early while retaining alternatives longer for the final selection.

On Wan2.2 Physics-IQ with $N=24$, the first and second decisions occur at mean steps 4.95 and 25.4, respectively, so generating one video requires $24\times4.95+8\times20.45+24.6\approx307$ denoising steps.
By comparison, Best-of-16 requires $16\times50=800$ denoising steps.

\section{Late aesthetic guidance}\label{sec:s_guidance}

\bfsection{Window}
Only the selected trajectory is guided.
One update is applied to the latent entering each of the steps 30--49 (20 updates), for every prompt and both generators.
The latest possible second pruning decision is at step 29 (\cref{sec:s_pruning}), so guidance never overlaps with selection.

\bfsection{Aesthetic score}
The generator-specific stitched aesthetic head (\cref{sec:s_stitch}) maps the noisy latent $z_d$, its noise level $\sigma_d$, and the empty prompt $c_{\mathrm a}$ to one LAION score per latent frame.
The score $a_\psi$ in \cref{eq:aesthetic_gradient} of the main paper is the sum of these frame scores.

\bfsection{Update}
Let $g_d=\nabla_{z_d}a_\psi$ denote the gradient for a latent with $F$ frames.
For the temporal operation, we flatten the channels and spatial positions of each frame into $m$ entries, so $g_d\in\mathbb R^{F\times m}$.
We smooth the gradient over time and keep the first frame fixed:
\begin{equation}
\tilde g_{d,0}=0,\qquad\tilde g_{d,1:F-1}=(I+\mu L)^{-1}g_{d,1:F-1}.
\label{eq:s_smooth}
\end{equation}
Here $L=D^\top D$, where $D\in\mathbb R^{(F-1)\times(F-1)}$ acts on the free frames $V\in\mathbb R^{(F-1)\times m}$ as $(DV)_1=V_1$ and $(DV)_f=V_f-V_{f-1}$ for $f=2,\ldots,F-1$.
$L$ is tridiagonal with diagonal $(2,\ldots,2,1)$ and off-diagonal $-1$.

Write $G=g_{d,1:F-1}$ and $\widetilde G=\tilde g_{d,1:F-1}$.
For $\mu\ge0$, the smoothed gradient in \cref{eq:s_smooth} is the unique solution to
\begin{equation}
\widetilde G=\argmax_V\bigl\{\langle G,V\rangle_{\mathrm F}-\tfrac12\|V\|_{\mathrm F}^2-\tfrac{\mu}{2}\|DV\|_{\mathrm F}^2\bigr\},
\label{eq:s_smoothing_objective}
\end{equation}
where $\langle A,B\rangle_{\mathrm F}=\operatorname{tr}(A^\top B)$ and $\|\cdot\|_{\mathrm F}$ is the Frobenius norm.
Since $I+\mu L$ is positive definite, the objective is strictly concave.
Its stationarity condition, $(I+\mu L)V=G$, gives the closed-form solution in \cref{eq:s_smooth}.
The three terms respectively encourage alignment with the reward gradient, limit the update magnitude, and penalize temporal variation.

The latent is then moved by a fixed fraction $\eta$ of its norm:
\begin{equation}
z_d^{+}=z_d+\eta\,\frac{\|z_d\|_2}{\max(\|\tilde g_d\|_2,\varepsilon)}\,\tilde g_d ,
\label{eq:s_update}
\end{equation}
with norms over the whole latent tensor, $\eta=2\times10^{-3}$, $\mu=100$, and $\varepsilon=10^{-30}$.
To preserve the conditioning image in image-to-video generation, we restore the first latent frame to its value before the aesthetic update. Sampling then continues from $z_d^{+}$.

\section{Implementation details of Stitch training}\label{sec:s_stitch}

For each generator, PALA trains separate physics and aesthetic interfaces connected to that generator's frozen prefix.
All generator weights remain fixed.

\bfsection{Physics heads}
Each stitched physics model connects the first four Transformer layers of Wan2.2 or the first ten of Cosmos3-Nano to V-JEPA~2 after its second encoder layer through a learned stitching layer.
The prefix receives the noisy latent, its noise level, and the caption embedding.
The retained V-JEPA~2 encoder layers and predictor estimate future features for seven temporal windows of four latent frames (16 video frames).
A frozen copy of the target branch provides the comparison features, and the score is the cosine distance averaged over windows (main paper, \cref{sec:rewards}).
For both generators, we jointly train the stitching layer, retained encoder layers, and predictor; the target branch does \mbox{not receive gradients.}

Training uses Physics101~\cite{wu2016physics101}, PISA~\cite{li2025pisa}, and WISA-80K~\cite{wang2025wisa} clips for image-to-video generation conditioned on their first frames, and VideoPhy-2 training captions~\cite{bansal2025videophy2} for text-to-video generation.
Training inputs are disjoint from evaluation inputs.
Each generated trajectory is labeled with the terminal surprise $S(x)$ of its completed video (main paper, \cref{eq:terminal_surprise}).
The pairwise ranking loss (main paper, \cref{eq:ranking_loss}) uses $\tau_{\mathrm r}=0.02$ and omits equal-label pairs.
Both models use AdamW on 16 NVIDIA GH200 GPUs, with a learning rate of $10^{-5}$ ($5\times$ for the stitching layer), zero weight decay, 100 warm-up steps, gradient clipping at 1.0, and a global batch of 128 window samples.

\bfsection{Aesthetic heads}
The Wan2.2 and Cosmos3-Nano interfaces connect their first eight and twelve Transformer layers, respectively, to layer 8 of the CLIP ViT-L/14 image encoder.
Both interfaces use an empty prompt; the retained CLIP layers and LAION MLP produce a per-frame score.
We train each stitching layer and retained CLIP layers while keeping the LAION MLP frozen.

Following StitchVM~\cite{go2026stitchvm}, we train both heads in two stages on 11{,}592 OpenVid clips~\cite{nan2025openvid}, using the original LAION aesthetic predictor on clean clips as the teacher.
Stage 1 fits the stitching layer in closed form to align noisy diffusion features with clean CLIP layer-8 features.
Stage 2 jointly trains the stitching layer and retained CLIP layers to match the teacher's final CLIP token features, normalized image embeddings, and LAION scores using Smooth-$L_1$ losses.
We train for five epochs with AdamW on four NVIDIA GH200 GPUs, using a learning rate of $10^{-5}$ ($5\times$ for the stitching layer), 100 warm-up steps, and a batch size of 2 per GPU.
During guidance, gradients propagate to the noisy latent while all model parameters remain fixed.

\begin{table*}[!t]
\caption{Physics-IQ Verified sub-metrics for the results in \cref{tab:main_results} of the main paper.}
\label{tab:s_piq_detail}
\centering\footnotesize
\setlength{\tabcolsep}{3.5pt}
\resizebox{\textwidth}{!}{%
\begin{tabular}{@{}l*{10}{c}@{}}
\toprule
 & \multicolumn{5}{c}{Wan2.2} & \multicolumn{5}{c}{Cosmos3-Nano} \\
\cmidrule(lr){2-6}\cmidrule(lr){7-11}
\multicolumn{1}{c}{Method} & \makecell[c]{Spatial\\IoU $\uparrow$} & \makecell[c]{Spatiotemporal\\IoU $\uparrow$} & \makecell[c]{Weighted spatial\\IoU $\uparrow$} & MSE $\downarrow$ & \makecell[c]{\textbf{Physics-IQ}\\\textbf{(final)} $\uparrow$} & \makecell[c]{Spatial\\IoU $\uparrow$} & \makecell[c]{Spatiotemporal\\IoU $\uparrow$} & \makecell[c]{Weighted spatial\\IoU $\uparrow$} & MSE $\downarrow$ & \makecell[c]{\textbf{Physics-IQ}\\\textbf{(final)} $\uparrow$} \\
\midrule
Single sample ($N=1$) & 0.236 & 0.175 & 0.138 & 0.0090 & 30.03 & 0.259 & 0.135 & 0.147 & 0.0077 & 32.06 \\
Best-of-2 & 0.241 & 0.198 & 0.145 & 0.0085 & 31.79 & 0.262 & 0.153 & 0.154 & 0.0073 & 33.58 \\
Best-of-4 & 0.243 & 0.218 & 0.149 & 0.0081 & 33.06 & 0.261 & 0.170 & 0.157 & 0.0070 & 34.74 \\
Best-of-8 & 0.243 & 0.234 & 0.151 & 0.0079 & 33.91 & 0.255 & 0.183 & 0.156 & 0.0067 & 35.41 \\
Best-of-16 & 0.246 & 0.248 & 0.152 & 0.0080 & 34.81 & 0.245 & 0.190 & 0.153 & 0.0064 & 35.60 \\
WMReward & 0.249 & 0.245 & 0.154 & 0.0080 & 34.99 & 0.246 & 0.185 & 0.154 & 0.0064 & 35.80 \\
GeoPhy++ & 0.254 & 0.272 & 0.160 & 0.0090 & 35.14 & 0.247 & 0.218 & 0.154 & 0.0082 & 35.11 \\
FKSteering $+$ Stitch & 0.245 & 0.253 & 0.150 & 0.0076 & 35.34 & 0.259 & 0.232 & 0.160 & 0.0062 & 37.14 \\
Beam search $+$ Stitch & 0.248 & 0.260 & 0.158 & 0.0076 & 35.62 & 0.259 & 0.212 & 0.158 & 0.0062 & 36.47 \\
PhaseLock & 0.244 & 0.167 & 0.140 & 0.0088 & 33.24 & 0.263 & 0.109 & 0.145 & 0.0078 & 32.29 \\
\midrule
$\mathrm{PALA}_{16}^{*}$ & 0.240 & 0.278 & 0.150 & 0.0076 & 36.63 & 0.253 & 0.237 & 0.160 & 0.0065 & 37.11 \\
$\mathrm{PALA}_{16}$ & 0.236 & 0.275 & 0.144 & 0.0076 & 36.09 & 0.250 & 0.239 & 0.156 & 0.0065 & 36.79 \\
$\mathrm{PALA}_{24}^{*}$ & 0.239 & 0.289 & 0.148 & 0.0074 & 37.12 & 0.263 & 0.244 & 0.163 & 0.0065 & 37.97 \\
$\mathrm{PALA}_{24}$ & 0.243 & 0.287 & 0.152 & 0.0074 & 37.07 & 0.253 & 0.245 & 0.153 & 0.0066 & 37.23 \\
\bottomrule
\end{tabular}}
\end{table*}

\section{Baseline configurations}\label{sec:s_baselines}

All baselines use the same generator weights, resolution, frame count, 50-step UniPC sampler, text prompts, and (where applicable) conditioning images as PALA, and share initial-noise draws whenever they sample several candidates.
Outputs are scored with the same released judges and settings used for PALA.

\bfsection{Best-of-$N$}
Each candidate is generated to completion, decoded, and scored by terminal surprise, and the candidate with the lowest surprise is delivered.
On Physics-IQ the choice is made per scene, using the surprise averaged over the three views.

\bfsection{GeoPhy++}
We run the authors' released code without modification (selection and verification entry points, released checkpoints), with its \texttt{plusplus} configuration, on our 16-candidate Best-of-$N$ pools, so it differs from Best-of-16 only in the selection rule.

\bfsection{FKSteering and Beam search with Stitch}
Both methods use the stitched physics model for their intermediate signal and terminal surprise for the final choice, so they differ from PALA in the search procedure.
Their configurations are adapted from the original methods, with particle counts and schedules set so that their cost is comparable to PALA's.
FKSteering~\cite{singhal2025general} runs six particles and resamples at the inputs of steps 5, 10, 15, 20, and 25 with weights $\propto\exp(-2\hat s)$, where $\hat s$ is the physics score standardized across particles; all six particles are completed and the one with the lowest terminal surprise is delivered.
Each duplicate particle produced by resampling is re-noised like a Beam search branch (see below), which brings FKSteering to an average of 337 particle-denoising steps per delivered video on Wan2.2.
Beam search~\cite{ma2025inference} also starts from six particles; at steps 5, 10, 15, 20, and 25 it keeps the best two, and each continues as itself plus two branches; at step 29 it keeps the best three, which are completed.
A branch re-noises the current latent two steps back along the forward process with fresh noise and restarts the solver's multistep history; the conditioning frame is never re-noised.

\bfsection{PhaseLock}
The released PhaseLock code targets CogVideoX~\cite{yang2025cogvideox}, so we port it to Wan2.2 and Cosmos3-Nano.
A two-step generation from the same initial noise provides the temporal prior.
At each step during the first half of sampling, the latent frames after the first are moved toward the prior's frame-to-frame differences, $z_{1:}\leftarrow z_{1:}+\lambda_t(\Delta z^{\mathrm{prior}}-\Delta z)$, with $\lambda_t$ decaying linearly from 0.05 at step 0 to zero at step 25, as in the official implementation.
UniPC's corrector is disabled on guided steps to prevent it from overwriting the update.
For image-to-video, the prior's first frame is set to the conditioning frame.

\bfsection{WMReward}
Following its reported configuration, WMReward~\cite{Yuan_2026_CVPR} adds surprise-gradient guidance to surprise-based Best-of-16.
We use gradient strength $\omega_s=0.005$ and apply one update every five steps (steps $0,5,\ldots,45$), using V-JEPA~2 ViT-g at resolution 256 with a temporal stride of 8 and backpropagating through the VAE decoder.
Every candidate is guided, and the final choice is based \mbox{on terminal surprise.}

\begin{table*}[!t]
\caption{Percentage changes in mean aesthetic scores relative to single-sample ($N=1$) outputs on matched prompts. Each generator block ends with the six-evaluator mean reported in \cref{tab:baseline_aesthetics} of the main paper. PALA uses only LAION for aesthetic guidance; the other five evaluators are held out.}
\label{tab:s_aesthetics}
\centering\footnotesize
\setlength{\tabcolsep}{2.3pt}
\resizebox{\textwidth}{!}{%
\begin{tabular}{@{}l*{14}{c}@{}}
\toprule
 & \multicolumn{7}{c}{Wan2.2} & \multicolumn{7}{c}{Cosmos3-Nano} \\
\cmidrule(lr){2-8}\cmidrule(lr){9-15}
\multicolumn{1}{c}{Method} & LAION & NIMA & \makecell[c]{NIMA\\VGG} & \makecell[c]{MUSIQ\\AVA} & LIQE & DBCNN & \textbf{Mean} & LAION & NIMA & \makecell[c]{NIMA\\VGG} & \makecell[c]{MUSIQ\\AVA} & LIQE & DBCNN & \textbf{Mean} \\
\midrule
\multicolumn{15}{c}{\textbf{Physics-IQ}} \\
Best-of-8 & $-0.01$ & $-0.29$ & $-0.22$ & $+0.00$ & $+1.86$ & $+0.69$ & $+0.34$ & $+0.06$ & $-0.19$ & $+0.11$ & $+0.15$ & $+2.22$ & $+0.93$ & $+0.55$ \\
Best-of-16 & $-0.14$ & $-0.44$ & $-0.26$ & $+0.05$ & $+2.20$ & $+0.83$ & $+0.37$ & $-0.01$ & $-0.45$ & $+0.13$ & $+0.15$ & $+2.23$ & $+0.87$ & $+0.49$ \\
WMReward  & $+0.09$ & $+0.40$ & $+0.00$ & $+0.43$ & $+2.13$ & $+0.64$ & $+0.62$ & $+0.04$ & $-0.60$ & $+0.12$ & $+0.23$ & $+2.12$ & $+1.26$ & $+0.53$ \\
GeoPhy++ & $+0.14$ & $+0.01$ & $+0.08$ & $+0.32$ & $+1.74$ & $+1.06$ & $+0.56$ & $+0.41$ & $+0.46$ & $+0.38$ & $+0.44$ & $+2.40$ & $+1.22$ & $+0.89$ \\
FKSteering $+$ Stitch & $+0.00$ & $+0.00$ & $-0.08$ & $+0.17$ & $+2.93$ & $+1.28$ & $+0.72$ & $+0.15$ & $+0.27$ & $+0.52$ & $+0.57$ & $+5.18$ & $+2.32$ & $+1.50$ \\
Beam search $+$ Stitch & $+0.05$ & $-0.22$ & $-0.60$ & $+0.20$ & $+2.26$ & $+1.13$ & $+0.47$ & $+0.17$ & $+0.24$ & $+0.66$ & $+0.75$ & $+5.09$ & $+2.38$ & $+1.55$ \\
PhaseLock & $-0.11$ & $-0.06$ & $-0.35$ & $-0.16$ & $+0.52$ & $-0.36$ & $-0.09$ & $-0.20$ & $-0.24$ & $+0.01$ & $-0.13$ & $-1.12$ & $-0.49$ & $-0.36$ \\
$\mathrm{PALA}_{24}^{*}$ & $+0.06$ & $-0.24$ & $-0.41$ & $+0.21$ & $+4.38$ & $+1.75$ & $+0.96$ & $+0.37$ & $+0.44$ & $+0.70$ & $+0.56$ & $+6.51$ & $+2.85$ & $+1.90$ \\
$\mathrm{PALA}_{24}$ & $+3.45$ & $+3.35$ & $+2.74$ & $+2.15$ & $+5.31$ & $+2.77$ & $+3.30$ & $+3.50$ & $+3.66$ & $+3.12$ & $+2.18$ & $+7.66$ & $+3.81$ & $+3.99$ \\
\midrule

\multicolumn{15}{c}{\textbf{VideoPhy-1}}  \\
Best-of-8 & $+0.09$ & $-2.01$ & $-1.73$ & $-0.72$ & $-2.78$ & $-0.11$ & $-1.21$ & $-2.07$ & $-1.96$ & $-1.39$ & $-1.80$ & $+3.60$ & $+4.41$ & $+0.13$ \\
Best-of-16 & $+0.05$ & $-1.86$ & $-1.16$ & $+0.14$ & $+7.06$ & $+4.20$ & $+1.40$ & $-1.93$ & $-1.45$ & $-0.59$ & $-0.81$ & $+9.35$ & $+8.60$ & $+2.20$ \\
WMReward  & $+0.33$ & $-1.65$ & $-1.23$ & $+0.01$ & $+6.40$ & $+3.95$ & $+1.30$ & $-2.35$ & $-1.93$ & $-0.37$ & $-0.56$ & $+7.94$ & $+7.93$ & $+1.78$ \\
GeoPhy++ & $+0.87$ & $-0.58$ & $+0.19$ & $+0.44$ & $+3.12$ & $+3.70$ & $+1.29$ & $-0.48$ & $+0.37$ & $+0.94$ & $-0.26$ & $+10.01$ & $+7.48$ & $+3.01$ \\
FKSteering $+$ Stitch & $+1.37$ & $-1.48$ & $-0.90$ & $-0.01$ & $+2.95$ & $+4.03$ & $+0.99$ & $+0.01$ & $-1.14$ & $-0.43$ & $-1.38$ & $+10.51$ & $+8.80$ & $+2.73$ \\
Beam search $+$ Stitch & $+1.12$ & $-1.15$ & $-0.83$ & $-0.13$ & $+3.53$ & $+4.20$ & $+1.13$ & $-0.19$ & $-0.81$ & $-0.70$ & $-1.12$ & $+12.40$ & $+9.61$ & $+3.20$ \\
PhaseLock & $-1.12$ & $-1.66$ & $-2.25$ & $-1.20$ & $-6.73$ & $-3.70$ & $-2.77$ & $-0.65$ & $-1.32$ & $-0.98$ & $-0.92$ & $-4.50$ & $-1.95$ & $-1.72$ \\
$\mathrm{PALA}_{24}^{*}$ & $+1.84$ & $-0.15$ & $+0.96$ & $+1.82$ & $+15.81$ & $+8.72$ & $+4.83$ & $+1.32$ & $+0.22$ & $+1.96$ & $+0.80$ & $+20.13$ & $+9.66$ & $+5.68$ \\
$\mathrm{PALA}_{24}$ & $+8.83$ & $+3.76$ & $+4.10$ & $+4.44$ & $+19.06$ & $+12.50$ & $+8.78$ & $+8.14$ & $+3.47$ & $+4.97$ & $+3.01$ & $+24.99$ & $+12.73$ & $+9.55$ \\
\midrule

\multicolumn{15}{c}{\textbf{VideoPhy-2}} \\
Best-of-8 & $-0.43$ & $-0.71$ & $-0.61$ & $-2.16$ & $-2.13$ & $-6.59$ & $-2.11$ & $-1.26$ & $-0.58$ & $-0.93$ & $-1.00$ & $+7.67$ & $+9.73$ & $+2.27$ \\
Best-of-16 & $-0.33$ & $-1.65$ & $-0.10$ & $-0.62$ & $+9.92$ & $-2.48$ & $+0.79$ & $-1.16$ & $-0.42$ & $-0.34$ & $-0.39$ & $+14.75$ & $+12.16$ & $+4.10$ \\
WMReward & $+0.25$ & $-2.03$ & $-0.75$ & $+0.32$ & $+8.46$ & $-3.88$ & $+0.40$ & $-1.95$ & $-0.66$ & $-0.19$ & $+0.03$ & $+12.74$ & $+11.53$ & $+3.58$ \\
GeoPhy++ & $+0.23$ & $-0.12$ & $-0.73$ & $-0.58$ & $+2.56$ & $-2.89$ & $-0.26$ & $+0.05$ & $+0.28$ & $-0.11$ & $-0.61$ & $+12.11$ & $+10.84$ & $+3.76$ \\
FKSteering $+$ Stitch & $+0.90$ & $+0.28$ & $+0.42$ & $-1.47$ & $+2.89$ & $-5.12$ & $-0.35$ & $-0.14$ & $-0.66$ & $-0.80$ & $-1.13$ & $+13.67$ & $+12.84$ & $+3.96$ \\
Beam search $+$ Stitch & $+1.17$ & $-0.06$ & $-0.05$ & $-1.18$ & $+3.96$ & $-3.29$ & $+0.09$ & $-0.11$ & $-0.25$ & $-0.75$ & $-0.83$ & $+14.90$ & $+13.41$ & $+4.40$ \\
PhaseLock & $-0.85$ & $-0.89$ & $-1.29$ & $-2.98$ & $-15.65$ & $-16.75$ & $-6.40$ & $-0.59$ & $-0.62$ & $-0.68$ & $-0.37$ & $-2.19$ & $-0.86$ & $-0.89$ \\
$\mathrm{PALA}_{24}^{*}$ & $+1.27$ & $+0.38$ & $+1.48$ & $-0.35$ & $+8.81$ & $-6.94$ & $+0.78$ & $+0.84$ & $+0.66$ & $+1.00$ & $+0.39$ & $+22.71$ & $+14.72$ & $+6.72$ \\
$\mathrm{PALA}_{24}$ & $+7.40$ & $+4.33$ & $+4.83$ & $+2.27$ & $+10.86$ & $-3.93$ & $+4.29$ & $+6.28$ & $+3.58$ & $+3.47$ & $+2.25$ & $+26.02$ & $+17.51$ & $+9.85$ \\
\midrule

\multicolumn{15}{c}{\textbf{Morpheus}}  \\
Best-of-8 & $-0.24$ & $-0.24$ & $-0.22$ & $+0.22$ & $+1.12$ & $-0.24$ & $+0.07$ & $-1.04$ & $-0.12$ & $-0.25$ & $+0.04$ & $+1.35$ & $-0.54$ & $-0.09$ \\
Best-of-16 & $-1.04$ & $-1.28$ & $-1.20$ & $-0.12$ & $+0.68$ & $-0.72$ & $-0.61$ & $-1.13$ & $-0.36$ & $-0.37$ & $+0.07$ & $+4.01$ & $-0.42$ & $+0.30$ \\
WMReward  & $-1.01$ & $-0.90$ & $-1.32$ & $+0.53$ & $+0.54$ & $-0.20$ & $-0.39$ & $-1.52$ & $+0.27$ & $-0.76$ & $+0.22$ & $+3.33$ & $-1.52$ & $+0.00$ \\
GeoPhy++ & $+0.85$ & $+0.38$ & $+0.63$ & $+1.02$ & $+1.39$ & $+0.12$ & $+0.73$ & $-0.30$ & $+0.62$ & $+1.82$ & $+0.01$ & $+0.76$ & $-1.16$ & $+0.29$ \\
FKSteering $+$ Stitch & $-0.69$ & $-0.08$ & $-0.95$ & $+0.01$ & $+0.38$ & $+0.03$ & $-0.22$ & $-0.89$ & $-0.09$ & $-1.14$ & $-0.08$ & $+3.89$ & $+0.71$ & $+0.40$ \\
Beam search $+$ Stitch & $-0.36$ & $-1.15$ & $-1.17$ & $+0.17$ & $+2.65$ & $+0.24$ & $+0.06$ & $-1.07$ & $+0.26$ & $-0.68$ & $+0.15$ & $+4.06$ & $+0.26$ & $+0.50$ \\
PhaseLock & $-0.15$ & $-0.15$ & $+0.19$ & $+0.07$ & $+0.79$ & $-0.15$ & $+0.10$ & $-0.56$ & $+0.30$ & $+0.45$ & $+0.01$ & $+0.20$ & $+0.20$ & $+0.10$ \\
$\mathrm{PALA}_{24}^{*}$ & $-0.73$ & $-0.85$ & $-1.65$ & $+0.18$ & $+3.28$ & $+0.15$ & $+0.06$ & $-1.32$ & $+0.01$ & $-1.94$ & $-0.20$ & $+7.25$ & $+0.95$ & $+0.79$ \\
$\mathrm{PALA}_{24}$ & $+4.17$ & $+2.49$ & $+0.01$ & $+2.82$ & $+4.80$ & $+1.09$ & $+2.56$ & $+4.01$ & $+3.10$ & $-0.93$ & $+2.10$ & $+7.76$ & $+1.50$ & $+2.92$ \\
\bottomrule
\end{tabular}}
\end{table*}

\begin{table*}[!t]
\caption{Guidance-window results relative to matched $\mathrm{PALA}_{24}^{*}$ outputs. P-IQ: Physics-IQ; VP: VideoPhy. $P_0$ is the reference physical score; cost $P_0-P$ uses Physics-IQ points, VideoPhy PC percentage points, or Morpheus dynamical-score units. Aesthetic changes and their mean $\bar a$ are percentages. $R$ measures percentage physical loss per 1\% mean aesthetic gain; lower is better (\cref{eq:s_aesthetic_gain,eq:s_guidance_tradeoff}).}
\label{tab:s_guidance_window}
\centering\footnotesize
\setlength{\tabcolsep}{2.5pt}
\renewcommand{\arraystretch}{0.97}
\resizebox{.96\textwidth}{!}{%
\begin{tabular}{@{}l*{12}{c}@{}}
\toprule
\multicolumn{1}{c}{Model}
& Benchmark ($n$)
& Window
& $P_0$
& \makecell[c]{Phys.\\cost $\downarrow$}
& LAION
& NIMA
& \makecell[c]{NIMA\\VGG}
& \makecell[c]{MUSIQ\\AVA}
& LIQE
& DBCNN
& $\bar a\uparrow$
& \makecell[c]{$R\downarrow$\\(main \cref{fig:guidance_window})} \\
\midrule

Wan2.2
& \multirow{3}{*}{P-IQ (198)}
& Early
& \multirow{3}{*}{$37.12$}
& $9.96$
& $+6.84$ & $+17.40$ & $+13.91$ & $+11.02$ & $+6.69$ & $+15.47$
& $+11.89$ & $2.26$ \\
& & Middle &
& $4.44$
& $+5.56$ & $+8.86$ & $+6.70$ & $+5.01$ & $-0.33$ & $+4.73$
& $+5.09$ & $2.35$ \\
& & Late &
& $0.05$
& $+3.39$ & $+3.60$ & $+3.16$ & $+1.94$ & $+0.89$ & $+1.00$
& $+2.33$ & $0.06$ \\

\cmidrule(lr){2-13}
& \multirow{3}{*}{VP-1 (344)}
& Early
& \multirow{3}{*}{$32.56$}
& $21.51$
& $+13.74$ & $+17.70$ & $+16.57$ & $+12.69$ & $+19.77$ & $+28.86$
& $+18.22$ & $3.63$ \\
& & Middle &
& $12.79$
& $+12.09$ & $+10.37$ & $+8.62$ & $+7.16$ & $+5.12$ & $+11.18$
& $+9.09$ & $4.32$ \\
& & Late &
& $2.03$
& $+6.86$ & $+3.92$ & $+3.11$ & $+2.57$ & $+2.81$ & $+3.48$
& $+3.79$ & $1.65$ \\

\cmidrule(lr){2-13}
& \multirow{3}{*}{VP-2 (600)}
& Early
& \multirow{3}{*}{$65.17$}
& $13.17$
& $+12.62$ & $+17.21$ & $+15.90$ & $+12.33$ & $+17.37$ & $+27.04$
& $+17.08$ & $1.18$ \\
& & Middle &
& $8.50$
& $+10.15$ & $+9.21$ & $+7.86$ & $+6.72$ & $+3.99$ & $+10.18$
& $+8.02$ & $1.63$ \\
& & Late &
& $3.00$
& $+6.05$ & $+3.94$ & $+3.30$ & $+2.63$ & $+1.88$ & $+3.23$
& $+3.51$ & $1.31$ \\

\cmidrule(lr){2-13}
& \multirow{3}{*}{Morpheus (64)}
& Early
& \multirow{3}{*}{$0.678$}
& $0.122$
& $+12.06$ & $+19.04$ & $+13.80$ & $+13.68$ & $+23.81$ & $+22.30$
& $+17.45$ & $1.03$ \\
& & Middle &
& $-0.040$
& $+9.00$ & $+7.93$ & $+4.17$ & $+6.01$ & $+4.55$ & $+4.80$
& $+6.08$ & $-0.97$ \\
& & Late &
& $-0.022$
& $+4.94$ & $+3.37$ & $+1.69$ & $+2.64$ & $+1.47$ & $+0.94$
& $+2.51$ & $-1.29$ \\

\midrule[\heavyrulewidth]

Cosmos3-Nano
& \multirow{3}{*}{P-IQ (198)}
& Early
& \multirow{3}{*}{$37.97$}
& $11.87$
& $+7.51$ & $+17.61$ & $+14.79$ & $+10.27$ & $+1.83$ & $+11.30$
& $+10.55$ & $2.96$ \\
& & Middle &
& $4.30$
& $+5.87$ & $+9.99$ & $+8.29$ & $+5.42$ & $+2.02$ & $+5.69$
& $+6.21$ & $1.82$ \\
& & Late &
& $0.74$
& $+3.12$ & $+3.21$ & $+2.40$ & $+1.61$ & $+1.08$ & $+0.93$
& $+2.06$ & $0.95$ \\

\cmidrule(lr){2-13}
& \multirow{3}{*}{VP-1 (344)}
& Early
& \multirow{3}{*}{$26.45$}
& $16.57$
& $+8.96$ & $+14.57$ & $+14.61$ & $+10.86$ & $+14.02$ & $+26.44$
& $+14.91$ & $4.20$ \\
& & Middle &
& $13.66$
& $+10.68$ & $+9.99$ & $+8.14$ & $+6.47$ & $+9.96$ & $+9.84$
& $+9.18$ & $5.63$ \\
& & Late &
& $2.03$
& $+6.73$ & $+3.24$ & $+2.95$ & $+2.19$ & $+4.05$ & $+2.80$
& $+3.66$ & $2.10$ \\

\cmidrule(lr){2-13}
& \multirow{3}{*}{VP-2 (600)}
& Early
& \multirow{3}{*}{$59.00$}
& $14.33$
& $+6.59$ & $+13.30$ & $+12.86$ & $+10.51$ & $+9.49$ & $+21.33$
& $+12.35$ & $1.97$ \\
& & Middle &
& $7.17$
& $+7.94$ & $+8.73$ & $+7.35$ & $+5.89$ & $+8.07$ & $+9.72$
& $+7.95$ & $1.53$ \\
& & Late &
& $0.83$
& $+5.39$ & $+2.90$ & $+2.45$ & $+1.85$ & $+2.70$ & $+2.43$
& $+2.95$ & $0.48$ \\

\cmidrule(lr){2-13}
& \multirow{3}{*}{Morpheus (64)}
& Early
& \multirow{3}{*}{$0.525$}
& $0.021$
& $+10.70$ & $+18.16$ & $+13.84$ & $+11.90$ & $+16.44$ & $+17.77$
& $+14.80$ & $0.27$ \\
& & Middle &
& $-0.052$
& $+9.62$ & $+7.92$ & $+4.21$ & $+5.54$ & $+3.67$ & $+4.11$
& $+5.85$ & $-1.69$ \\
& & Late &
& $-0.022$
& $+5.40$ & $+3.09$ & $+1.03$ & $+2.30$ & $+0.48$ & $+0.54$
& $+2.14$ & $-1.96$ \\
\bottomrule
\end{tabular}}
\end{table*}

\section{Computational cost analysis}\label{sec:s_cost}

\bfsection{GPU time}
We estimate GPU-seconds per output from component-call counts and per-call runtimes measured on NVIDIA GH200 GPUs under matched configurations:
\begin{equation}
C=\sum_{k\in\{\mathrm{step,score,judge,dec}\}}n_kt_k+C_{\mathrm{guide}}.
\label{eq:s_cost}
\end{equation}
The counts $n_k$ cover denoising steps across all candidates, intermediate physics evaluations, terminal judgments (including decoding), and other decodes; $t_k$ is the corresponding runtime.
Both classifier-free-guidance passes count as one step, and decoding is counted only once.
$C_{\mathrm{guide}}$ includes aesthetic scoring and backpropagation.
These component-based estimates exclude model loading and file I/O.

For PALA, pruning at $d_1,d_2$ gives
\[
n_{\mathrm{step}}=Nd_1+K(d_2-d_1)+(T-d_2).
\]
Each candidate scored under \cref{sec:s_pruning} contributes one physics evaluation; only the final video is decoded, and no terminal judgment is needed.
$\mathrm{PALA}_{N}^{*}$ sets $C_{\mathrm{guide}}=0$.
Costs are averaged over outputs; speedup is the corresponding Best-of-16 mean cost divided by the method's mean cost.

\section{Extended metrics across all benchmarks}\label{sec:s_metrics}

\bfsection{Physics-IQ sub-metrics}
\Cref{tab:s_piq_detail} reports the four Physics-IQ sub-metrics behind the main-table score for every method: spatial IoU (where motion occurs), spatiotemporal IoU (where and when), weighted spatial IoU (where and how much), and pixel MSE.
Selection by surprise mainly raises spatiotemporal IoU: from the single sample to Best-of-16 it rises from 0.175 to 0.248 on Wan2.2 and from 0.135 to 0.190 on Cosmos3-Nano, while spatial and weighted spatial IoU change little.
$\mathrm{PALA}_{24}^{*}$ raises spatiotemporal IoU further (0.289 and 0.244). On Wan2.2 it also has the lowest MSE of all methods (0.0074); on Cosmos3-Nano, FKSteering, Beam search, Best-of-16, and WMReward reach a lower MSE than $\mathrm{PALA}_{24}^{*}$.
Late guidance keeps all four sub-metrics close to those of $\mathrm{PALA}_{24}^{*}$.

\bfsection{Per-evaluator aesthetic changes}
\Cref{tab:s_aesthetics} expands the six-evaluator averages reported in the main paper.
Selection, search, and gradient guidance based on physics rewards do not consistently improve LAION scores, and their effects on the other aesthetic metrics are mixed.
Adding late aesthetic guidance improves all six scores: $\mathrm{PALA}_{24}$ exceeds $\mathrm{PALA}_{24}^{*}$ on every evaluator for all four benchmarks \mbox{and both generators.}

\bfsection{Guidance windows per evaluator}
To compare when aesthetic guidance best preserves physical quality, we apply 20 updates in the early (0--19), middle (15--34), or late (30--49) window, holding the selected seed and conditioning fixed.
Each guided output is compared with its matching unguided $\mathrm{PALA}_{24}^{*}$ output.
\Cref{tab:s_guidance_window} reports all 24 model-benchmark-window combinations underlying \cref{fig:guidance_window} of the main paper.

Let $A_j^w$ and $A_j^0$ be evaluator $j$'s mean scores over the matched guided and unguided outputs.
Its percentage change and the equal-weight mean over the six evaluators are
\begin{equation}
\Delta_j=100\frac{A_j^w-A_j^0}{A_j^0},\qquad
\bar a=\frac{1}{6}\sum_{j=1}^{6}\Delta_j.
\label{eq:s_aesthetic_gain}
\end{equation}
This is a relative change of mean scores, not a mean of per-video percentage changes.

Let $P_0$ and $P$ be the corresponding physical scores: Physics-IQ, VideoPhy PC pass rate, or Morpheus dynamical score.
The table reports the signed physical cost $P_0-P$ in each metric's native units.
For comparison across benchmarks, we express the relative physical loss $\ell_{\mathrm p}$ as a percentage, matching the units of $\bar a$.
Their ratio $R$ gives the physical loss per unit aesthetic gain plotted in \cref{fig:guidance_window}:
\begin{equation}
\ell_{\mathrm p}=100\frac{P_0-P}{P_0},\qquad
R=\frac{\ell_{\mathrm p}}{\bar a}.
\label{eq:s_guidance_tradeoff}
\end{equation}
All measured values of $\bar a$ are positive, so lower $R$ is better and negative $R$ indicates physical improvement.
We compute $R$ from the six recorded evaluator changes before rounding their mean for display.

\section{Additional ablation studies}\label{sec:s_ablations}

Following \cref{sec:ablations} of the main paper, we examine adaptive pruning, reward stitching, and guidance direction and strength.
All ablations use Wan2.2 on Physics-IQ unless noted.

\subsection{Adaptive pruning}\label{sec:s_pruning_ablations}

These experiments expand the ``Candidates and survivors'' paragraph in \cref{sec:ablations} of the main paper, isolating the pruning strategy without aesthetic guidance.

\begin{table}[!t]
\caption{Candidates $N$ and survivors $K$ on Wan2.2 Physics-IQ (no late guidance). Counts of denoising steps and intermediate physics evaluations are averaged per delivered video; GPU-s are computed using \cref{eq:s_cost}, with speedup relative to Best-of-16. $K=1$ selects at the first decision, so there is no second decision; $N=K=8$ skips the first pruning.}
\label{tab:s_nk}
\centering\small
\setlength{\tabcolsep}{4pt}
\begin{tabular}{@{}cccccc@{}}
\toprule
$N$ & $K$ & Physics-IQ & Steps & Evaluations & GPU-s (speedup) \\
\midrule
24 & 8 & \textbf{37.12} & 307 & 105 & 1218 (2.44$\times$) \\
24 & 4 & 36.24 & 203 & 82 & 834 (3.56$\times$) \\
24 & 2 & 35.96 & 174 & 75 & 723 (4.10$\times$) \\
24 & 1 & 33.73 & 164 & 71 & 682 (4.35$\times$) \\
\midrule
16 & 8 & 36.63 & 270 & 83 & 1054 (2.81$\times$) \\
16 & 4 & 36.09 & 163 & 59 & 655 (4.53$\times$) \\
16 & 2 & 35.59 & 135 & 52 & 549 (5.40$\times$) \\
16 & 1 & 34.46 & 125 & 48 & 508 (5.84$\times$) \\
\midrule
8 & 8 & 35.16 & 218 & 53 & 825 (3.59$\times$) \\
8 & 4 & 34.68 & 120 & 32 & 463 (6.40$\times$) \\
8 & 2 & 34.14 & 93 & 25 & 360 (8.24$\times$) \\
8 & 1 & 33.53 & 83 & 21 & 319 (9.31$\times$) \\
\midrule
\multicolumn{2}{@{}c}{Best-of-16} & 34.81 & 800 & 0 & 2966 (1.00$\times$) \\
\multicolumn{2}{@{}c}{Best-of-8} & 33.91 & 400 & 0 & 1483 (2.00$\times$) \\
\bottomrule
\end{tabular}
\end{table}

\bfsection{Candidates and survivors}
\Cref{tab:s_nk} reports the full candidate-survivor grid.
At every pool size, Physics-IQ rises with the number of survivors, and for every $K\ge2$ it rises with the pool size.
Keeping a single survivor ($K=1$) removes the second decision and produces the largest single score drop at every $N$.
At similar cost, a larger pool with fewer survivors can outperform a smaller pool with more: $24\!\to\!4\!\to\!1$ reaches 36.24 at 834\,GPU-s, against 35.16 for $8\!\to\!8\!\to\!1$ at 825\,GPU-s.
Every setting with $N\ge16$ and $K\ge2$ exceeds Best-of-16 at 19--41\% of its cost.

\begin{figure}[!t]
\centering
\includegraphics[width=\columnwidth]{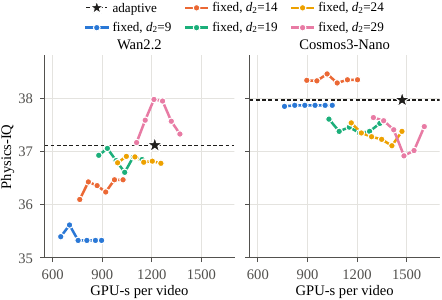}
\caption{Physics-IQ score versus GPU-seconds per video for adaptive and fixed selection on Wan2.2 and Cosmos3-Nano. Stars mark adaptive selection; colored curves group fixed configurations by their second decision step $d_2$. Within each curve, the six points from left to right correspond to $d_1=4,\ldots,9$. Dashed horizontal lines indicate the adaptive scores.}
\label{fig:s_fixed_adaptive}
\end{figure}

\bfsection{Adaptive \vs fixed decision steps}
To assess the need to tune decision steps per generator, we compare adaptive decisions with all 30 fixed schedules on Physics-IQ without aesthetic guidance (\cref{fig:s_fixed_adaptive}).
Fixed schedules prune $24\to8$ at $d_1\in\{4,\dots,9\}$ and select $8\to1$ at $d_2\in\{9,14,19,24,29\}$, sharing the same 24 initial seeds, stitched physics model, and finishing steps.
Against the deadline schedule $(d_1,d_2)=(9,29)$, adaptive decisions reduce GPU time by 11.1\% on Wan2.2 (1218 \vs 1370 GPU-s) and 8.3\% on Cosmos3-Nano (1473 \vs 1607 GPU-s), with comparable Physics-IQ scores (37.12 \vs 37.33 and 37.97 \vs 37.47).

The second decision step matters more: varying $d_1$ at fixed $d_2$ has little effect, but the best $d_2$ differs by generator.
On Wan2.2, only schedules with $d_2=29$ exceed the adaptive score, reaching 37.98 at 1213 GPU-s.
On Cosmos3-Nano, all $d_2=29$ schedules score lower than adaptive decisions (36.92--37.64), while $d_2=14$ performs best (up to 38.46).
Despite these different optimal schedules, the same adaptive rule remains within 0.9 points of the best fixed-schedule score for each generator.
This consistency supports its use across generators without separately \mbox{tuning decision steps.}

\begin{table}[!t]
\caption{Stopping-rule ablations on Wan2.2 Physics-IQ without late guidance. $\Delta$ is relative to the default adaptive setting.}
\label{tab:s_ablation_selection}
\centering
\small
\setlength{\tabcolsep}{4pt}
\resizebox{0.8\columnwidth}{!}{%
\begin{tabular}{@{}llcc@{}}
\toprule
\multicolumn{1}{c}{Block} & \multicolumn{1}{c}{Setting} & Physics-IQ & $\Delta$ \\
\midrule
Ours & $\mathrm{PALA}_{24}^{*}$, adaptive & \textbf{37.12} & -- \\
\midrule
First decision & window steps 1--6 & 36.79 & $-0.33$ \\
 & window steps 1--8 & 37.02 & $-0.10$ \\
Second decision & $\tau_2=0.90$ & 36.98 & $-0.14$ \\
\bottomrule
\end{tabular}}
\end{table}

\bfsection{Stopping rules}
We further test the decision windows and thresholds of the adaptive rule in \cref{sec:selection} of the main paper.
Moving the first-decision window to steps 1--6 or 1--8 (deployed: 3--9) changes Physics-IQ by at most 0.33 points, and lowering the second-decision threshold from 0.95 to 0.90 changes it by 0.14 points while committing earlier (\cref{tab:s_ablation_selection}).
The rule is therefore not sensitive to these settings, and we keep the defaults for all generators and benchmarks.

\begin{table}[!t]
\caption{Physics-scoring interface ablations extending main-paper \cref{tab:reward_efficiency}(a) to separate replacements at each decision. Wan2.2 Physics-IQ, without late guidance; $\Delta$ is relative to stitched scoring \mbox{at both decisions.}}
\label{tab:s_scoring_interface}
\centering
\small
\setlength{\tabcolsep}{4pt}
\resizebox{0.8\columnwidth}{!}{%
\begin{tabular}{@{}lcc@{}}
\toprule
\multicolumn{1}{c}{Scoring interface} & Physics-IQ & $\Delta$ \\
\midrule
Stitched at both decisions & \textbf{37.12} & -- \\
Decoded at first decision & 36.69 & $-0.43$ \\
Decoded at second decision & 36.57 & $-0.55$ \\
Decoded at both decisions & 36.14 & $-0.98$ \\
\bottomrule
\end{tabular}}
\end{table}

\subsection{Reward stitching}\label{sec:s_stitch_ablations}

We examine reward stitching in both physics selection \mbox{and aesthetic refinement.}

\bfsection{Physics scoring}
\Cref{tab:s_scoring_interface} expands the physics-scoring comparison in \cref{tab:reward_efficiency}(a) of the main paper by replacing stitching with decoded V-JEPA~2 scoring at the first, second, or both pruning decisions.
These replacements lower final Physics-IQ by 0.43--0.98 points, supporting stitched scoring \mbox{at both decisions.}

\begin{table}[!t]
\caption{Late-guidance interface on Wan2.2 Physics-IQ (steps 30--49, same selected trajectories, left view). All changes are relative to unguided outputs: P-IQ uses Physics-IQ points; aesthetic columns use percentage changes in mean scores. The final column averages the five evaluators not used for guidance, as in main-paper \cref{tab:reward_efficiency}(b).}
\label{tab:s_ablation_guidance}
\centering\footnotesize
\setlength{\tabcolsep}{2.5pt}
\resizebox{\columnwidth}{!}{%
\begin{tabular}{@{}l*{8}{c}@{}}
\toprule
\multicolumn{1}{c}{Update} & P-IQ & \textbf{LAION} & NIMA & \makecell[c]{NIMA\\VGG} & \makecell[c]{MUSIQ\\AVA} & LIQE & DBCNN & \makecell[c]{\textbf{Mean}\\\textbf{(other five)}} \\
\midrule
Stitch head & $-0.28$ & $+2.94$ & $+3.5$ & $+3.0$ & $+2.0$ & $+0.7$ & $+0.8$ & $+2.00$ \\
Decode $+$ LAION & $-0.09$ & $+5.14$ & $+0.4$ & $+0.6$ & $+0.4$ & $+0.2$ & $-0.3$ & $+0.26$ \\
\bottomrule
\end{tabular}}
\end{table}

\bfsection{Aesthetic gradients}
\Cref{tab:s_ablation_guidance} expands the aesthetic-update comparison in \cref{tab:reward_efficiency}(b) of the main paper into individual evaluator results to assess transfer beyond LAION.
Using matched selected trajectories at steps 30--49, we compare the stitched head with the original LAION aesthetic predictor on decoded predictions.
Both backpropagate to the latent with model parameters fixed.

Decoded guidance improves LAION more than stitching (5.14\% \vs 2.94\%).
Across the five evaluators not used for guidance (NIMA, NIMA-VGG, MUSIQ-AVA, LIQE, and DBCNN), its mean gain is smaller (0.26\% \vs 2.00\%).
Stitching therefore yields broader improvements across evaluators; both interfaces change Physics-IQ by less than 0.3 points.
The corresponding cost measurements in \cref{tab:reward_efficiency} of the main paper show $11\times$ faster physics scoring and $75.7\times$ faster aesthetic updates, including backpropagation.

\begin{table}[!t]
\caption{Guidance ablations on Wan2.2 Physics-IQ (center view), with matched selected trajectories and 20 updates at steps 30--49. G0 is the default ($\eta=2{\times}10^{-3}$, $\mu=100$); other rows change only the indicated setting. Physics-IQ columns give point changes relative to G0 over all 66 scenes, the 3 near-static scenes, and the remaining 63. LAION gives percentage changes in mean scores relative to unguided outputs. Schedules are detailed in \cref{sec:s_late_ablations}.}
\label{tab:s_sched}
\centering\small
\setlength{\tabcolsep}{3pt}
\resizebox{\columnwidth}{!}{%
\begin{tabular}{@{}clcccc@{}}
\toprule
ID & \multicolumn{1}{c}{Update setting} & All 66 & Static 3 & Other 63 & LAION \\
\midrule
G0 & \makecell[l]{Constant $\eta=2{\times}10^{-3}$\\Smoothing $\mu=100$} & -- & -- & -- & $+3.9\%$ \\
\addlinespace[2pt]
\hdashline[2pt/2pt]
\addlinespace[2pt]
G1 & Random direction & $+0.04$ & $-4.99$ & $+0.28$ & $\pm0.0\%$ \\
G2 & Constant $\eta=3{\times}10^{-3}$ & $-0.99$ & $-17.8$ & $-0.19$ & $+5.8\%$ \\
G3 & Constant $\eta=4{\times}10^{-3}$ & $-2.17$ & $-36.1$ & $-0.55$ & $+7.4\%$ \\
G4 & Smoothing $\mu=30$ & $+0.11$ & $-0.05$ & $+0.11$ & $+4.0\%$ \\
G5 & \makecell[l]{Linear ramp\\$\eta:(1\!\to\!3){\times}10^{-3}$} & $-0.41$ & $-11.0$ & $+0.09$ & $+3.7\%$ \\
G6 & \makecell[l]{Late boost\\$\eta:(2\!\to\!4){\times}10^{-3}$} & $-0.59$ & $-11.6$ & $-0.07$ & $+5.1\%$ \\
\bottomrule
\end{tabular}}
\end{table}

\subsection{Guidance direction and strength}\label{sec:s_late_ablations}

\Cref{tab:s_sched} expands the ``Guidance direction and strength'' paragraph in \cref{sec:ablations} of the main paper.
Following the guidance-window comparison in \cref{fig:guidance_window}, we fix the late window (steps 30--49), the stitched aesthetic interface, and the selected trajectories.
The default setting G0 uses $\eta=2\times10^{-3}$ and $\mu=100$ in \cref{eq:s_smooth,eq:s_update}; G1--G6 each change one setting.\looseness=-1

\bfsection{Gradient direction}
To isolate the role of gradient direction, G1 replaces the reward gradient with Gaussian noise while matching G0's smoothing, update norm, window, and trajectories.
This control gives negligible LAION gain ($\pm0.0\%$ \vs $+3.9\%$ for G0) and an overall Physics-IQ score within 0.04 points of G0 (\cref{tab:s_sched}).
This comparison supports the role of the reward-gradient direction in aesthetic improvement.

\bfsection{Strength and schedule}
We next examine how update strength, temporal smoothing, and the strength schedule affect the physical-aesthetic balance.
G2 and G3 use constant $\eta=3\times10^{-3}$ and $4\times10^{-3}$, respectively; G4 reduces $\mu$ from 100 to 30 while keeping the default strength.

To test whether reserving stronger updates for later steps limits physical degradation, we compare two schedules.
G5 (linear ramp) increases $\eta$ linearly from $10^{-3}$ at step 30 to $3\times10^{-3}$ at step 49.
G6 (late boost) keeps $\eta=2\times10^{-3}$ at steps 30--40 and doubles it to $4\times10^{-3}$ at steps 41--49, strengthening only the final nine updates.
Both retain the same 20-step window and $\mu=100$.

Stronger constant updates (G2--G3) raise LAION but lower Physics-IQ, with the largest losses on the three near-static scenes.
Across the other 63 scenes, the mean loss is at most 0.55 points even at twice the default strength.
The ramp and boost schedules (G5--G6) still incur losses of at least 11 points on the near-static subset, and the ramp yields no additional LAION gain over G0.
Weaker smoothing (G4) has only a small effect on either score.

\section{Spectral analysis}\label{sec:s_spectral}

We use spectral analysis to examine two questions behind PALA: how the estimated recoverability of coarse structure, motion-related content, and fine detail evolves under a reference noise model, and how guidance changes these components in the final outputs.
The second analysis compares final outputs from the same candidate and therefore focuses on gradient guidance: pruning only determines which candidates survive without modifying their latent states, whereas guidance directly updates them.
Below, we explain the frequency bands and measurements used in \cref{fig:spectral_commitment,fig:bandchange} of \mbox{the main paper.}

\bfsection{Latents and transform}
Wan2.2 and Cosmos3-Nano produce latents of the same shape: 48 channels, 31 latent frames, and $44\times80$ spatial positions.
A 3D Fourier transform of each channel describes how its content varies over time \mbox{and across space.}

For each frequency $\omega$, the temporal index $k_t\in\{-15,\ldots,15\}$ describes variation across the 31 latent frames: $k_t=0$ represents time-invariant content, and larger $|k_t|$ indicates faster changes.
The spatial frequency $f_s$ combines horizontal and vertical frequencies into a single magnitude, measured in cycles per latent-grid unit.
Low $f_s$ describes coarse spatial patterns; high $f_s$ describes fine detail.\looseness=-1

\bfsection{Bands}
We use the following three bands in the main paper:
\begin{itemize}[itemsep=0cm,topsep=0cm,parsep=0pt]
\item \emph{layout}: coarse content that stays constant over time ($k_t=0$, $f_s<0.025$);
\item \emph{motion}: slow changes of mid-scale structure ($1\le|k_t|\le5$, $0.025\le f_s<0.15$);
\item \emph{appearance}: fine detail that changes little over time ($|k_t|\le1$, $f_s\ge0.2$).
\end{itemize}
The rationale is to separate coarse structure from fine detail using spatial frequency, and stable content from changes across frames using temporal frequency.
These masks select three non-overlapping regions as interpretable proxies for the properties above; they do not exhaust the spectrum or define unique semantic categories.

\bfsection{Recoverable signal fraction}
We first estimate the recoverability of each frequency band under a reference noise model.
At a given noise level, stronger signal components have higher recoverability; weaker components need lower noise levels to reach the same fraction.
For this calculation, we model a noisy latent as $z_\sigma=(1-\sigma)\,z_{\mathrm{clean}}+\sigma\,\epsilon$, where $z_{\mathrm{clean}}$ is a clean video latent and $\epsilon$ is standard Gaussian noise independent of $z_{\mathrm{clean}}$.
For both generators, we evaluate recoverability using a common reference 50-step UniPC noise schedule $\sigma_0>\dots>\sigma_{49}$ (shift 5.0).

For each reported generator-benchmark combination, we estimate the clean-signal power $S_c(\omega)=\mathbb E|Z_{\mathrm{clean},c}(\omega)|^2$ from the corresponding unguided outputs, encoded with the generator's own VAE.
This quantity measures signal strength at frequency $\omega$ in channel $c$.
With $n_0$ denoting the power of standard Gaussian noise under the same spectral preprocessing, the signal-to-noise ratio at step $d$ is
\begin{equation}
\mathrm{SNR}_c(\omega,d)=\frac{(1-\sigma_d)^2\,S_c(\omega)}{\sigma_d^2\,n_0},
\end{equation}
which compares the remaining signal power with the noise power that obscures it.

For each channel and frequency, let $X$ and $Y$ denote the clean and noisy Fourier coefficients under the reference model at step $d$.
We choose the scalar $h$ to minimize the mean squared error (MSE) of the linear estimate $\hat X=hY$, with no constant term.
We define the recoverable fraction of signal power as one minus the normalized minimum MSE:
\begin{equation}
1-\frac{\min_h\mathbb E|X-hY|^2}{\mathbb E|X|^2}
=\frac{\mathrm{SNR}_c(\omega,d)}{1+\mathrm{SNR}_c(\omega,d)}.
\label{eq:s_linear_recoverability}
\end{equation}
This expression depends only on second moments and does not require Gaussian clean signals.

This fraction is near zero when noise dominates and approaches one when the signal dominates.
We average it across frequencies and channels within band $b$, giving greater weight to components with stronger clean signals:
\begin{equation}
D(b,d)=\frac{\sum_{c}\sum_{\omega\in b}S_c(\omega)\,\frac{\mathrm{SNR}_c(\omega,d)}{1+\mathrm{SNR}_c(\omega,d)}}{\sum_{c}\sum_{\omega\in b}S_c(\omega)} .
\end{equation}
Thus, $D$ near zero means that little of the band's signal power is recoverable by this linear estimator, while $D$ near one means that most is recoverable.
Once the clean spectrum is estimated, computing $D$ requires only the noise schedule and no further generator evaluations.
This reference model provides a quantitative basis for comparing signal recoverability across frequency bands throughout denoising.

\begin{table}[!t]
\caption{First steps at which the estimated recoverable fraction $D$ of each band reaches 0.5\,/\,0.9 under the reference noise model. Results cover both generators on Physics-IQ, VideoPhy-1, and VideoPhy-2; the VideoPhy-1 rows summarize \cref{fig:spectral_commitment} of the main paper. All six combinations preserve the same band \mbox{ordering at both thresholds.}}
\label{tab:s_kstar}
\centering\small
\setlength{\tabcolsep}{3pt}
\resizebox{0.9\columnwidth}{!}{%
\begin{tabular}{@{}lccc@{}}
\toprule
\multicolumn{1}{c}{Spectrum} & Layout & Motion & Appearance \\
\midrule
Wan2.2, Physics-IQ & 3\,/\,9 & 17\,/\,36 & 38\,/\,46 \\
Wan2.2, VideoPhy-1 & 3\,/\,7 & 17\,/\,37 & 39\,/\,47 \\
Wan2.2, VideoPhy-2 & 3\,/\,7 & 20\,/\,38 & 40\,/\,47 \\
\midrule
Cosmos3-Nano, Physics-IQ & 3\,/\,9 & 17\,/\,36 & 39\,/\,46 \\
Cosmos3-Nano, VideoPhy-1 & 3\,/\,8 & 20\,/\,39 & 40\,/\,47 \\
Cosmos3-Nano, VideoPhy-2 & 3\,/\,8 & 21\,/\,39 & 41\,/\,47 \\
\bottomrule
\end{tabular}%
}
\end{table}

\bfsection{Order of the bands}
Across both generators on Physics-IQ, VideoPhy-1, and VideoPhy-2, the reference-model curves reach 50\% recoverability at step 3 for layout, steps 17--21 for motion, and steps 38--41 for appearance (\cref{tab:s_kstar}).
The same ordering holds at 90\%, reached at steps 7--9, 36--39, and 46--47, respectively.
The predicted ordering is therefore consistent across all six generator-benchmark combinations at both thresholds.

\begin{table}[!t]
\caption{Estimated recoverable fraction $D$ of each band at the first step of each guidance window, evaluated under the reference noise model from the curves in \cref{fig:spectral_commitment} of the main \mbox{paper (VideoPhy-1 spectra).}}
\label{tab:s_open}
\centering\small
\setlength{\tabcolsep}{3pt}
\resizebox{\columnwidth}{!}{%
\begin{tabular}{@{}lcccc@{}}
\toprule
 & Window opens & Layout & Motion & Appearance \\
\midrule
Wan2.2 & Early (step 0) & 0.00 & 0.00 & 0.00 \\
 & Middle (step 15) & 0.99 & 0.44 & 0.02 \\
 & Late (step 30) & 1.00 & 0.81 & 0.19 \\
\midrule
Cosmos3-Nano & Early (step 0) & 0.00 & 0.00 & 0.00 \\
 & Middle (step 15) & 0.98 & 0.36 & 0.01 \\
 & Late (step 30) & 1.00 & 0.75 & 0.15 \\
\bottomrule
\end{tabular}}
\end{table}

For VideoPhy-1, when late guidance begins at step 30, the estimated recoverable fraction is 75--81\% for the motion band but only 15--19\% for the appearance band (\cref{tab:s_open}).
The reference model thus predicts greater recoverability for coarse and motion-related components than for fine detail at the start of late guidance.

\bfsection{Band changes under guidance}
The preceding calculation estimates recoverability under the reference noise model using spectra of unguided outputs.
We next quantify guidance-induced changes in the final outputs, examining whether late guidance produces larger relative changes in fine detail than in coarse structure and motion-related content.
We use the matched VideoPhy-1 outputs from the window study in \cref{sec:s_metrics}.
For each prompt, the unguided, early-, middle-, and late-guided videos share the selected candidate, \mbox{conditioning, and noise.}

We encode each video with its generator's VAE (round-trip PSNR above 38\,dB) and compute its Fourier coefficients $Z$.
For band $b$, we divide the energy of the guided--unguided difference by the unguided band's energy:
\begin{equation}
\mathcal R(b)=\frac{\sum\|Z_{\mathrm{guided}}(\omega)-Z_{\mathrm{unguided}}(\omega)\|^2}{\sum\|Z_{\mathrm{unguided}}(\omega)\|^2},
\end{equation}
where both sums run over $\omega\in b$, all channels, and all prompts.
This normalization expresses the difference between final outputs relative to the unguided signal strength in that band.
A value of $\mathcal R(b)=0$ indicates no change within band $b$; smaller values indicate smaller relative differences caused by guidance.

\begin{table}[!t]
\caption{Relative band change $\mathcal R$ of guided outputs against the unguided output of the same candidate (VideoPhy-1). These are the values plotted in \cref{fig:bandchange} of the main paper.}
\label{tab:s_band}
\centering\small
\setlength{\tabcolsep}{4pt}
\begin{tabular}{@{}lcccc@{}}
\toprule
 & Window & Layout & Motion & Appearance \\
\midrule
Wan2.2 & Early & 0.113 & 0.827 & 1.537 \\
 & Middle & 0.0058 & 0.129 & 0.497 \\
 & Late & 0.0011 & 0.069 & 0.301 \\
\midrule
Cosmos3-Nano & Early & 0.111 & 0.712 & 1.320 \\
 & Middle & 0.0046 & 0.124 & 0.382 \\
 & Late & 0.0008 & 0.062 & 0.213 \\
\bottomrule
\end{tabular}
\end{table}

From the early to the late window, the relative change falls by a factor of about 100--140 for layout, 12 for motion, and 5--6 for appearance (\cref{tab:s_band}).
The appearance-to-motion relative-change ratio, $\mathcal R(\mathrm{appearance})/\mathcal R(\mathrm{motion})$, increases from early to middle to late guidance: $1.86\to3.85\to4.36$ on Wan2.2 and $1.85\to3.08\to3.44$ on Cosmos3-Nano.
This trend indicates stronger relative selectivity toward the appearance band for both generators.
Together with the aesthetic-quality results in \cref{tab:s_aesthetics} and the reference-model recoverability ordering, these findings support PALA's use of late guidance for appearance refinement with reduced changes in the layout and motion bands.

\section{Additional qualitative comparisons}\label{sec:s_visuals}

\begin{figure*}[!t]
\centering
\includegraphics[width=\textwidth,height=.78\textheight,keepaspectratio]{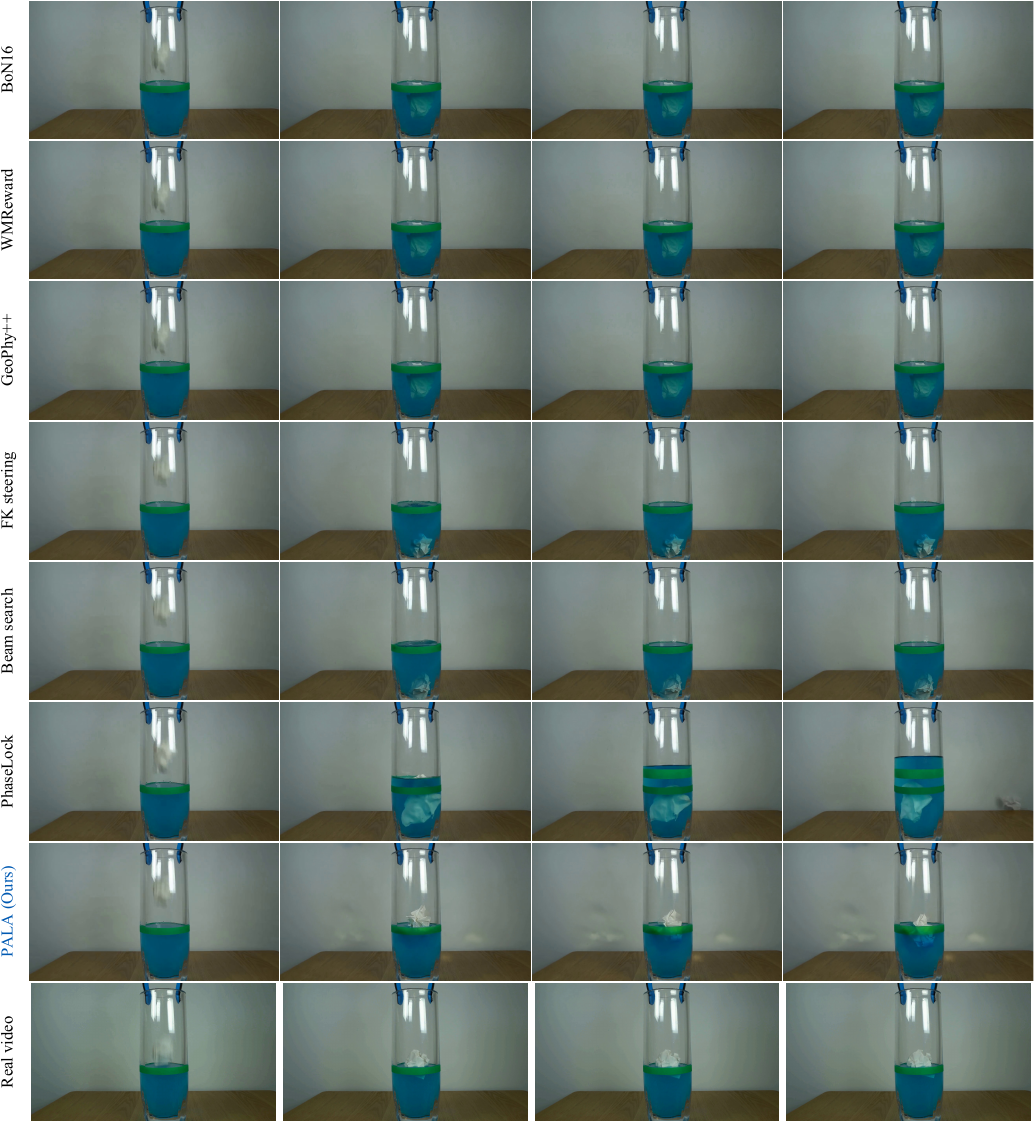}
\caption{Physical-quality comparison on the paper-in-water example. Each row shows four frames for one method; the real-video reference is shown last.}
\label{fig:s_physics_examples}
\end{figure*}

\begin{figure*}[!t]
\centering
\includegraphics[width=\textwidth,height=.78\textheight,keepaspectratio]{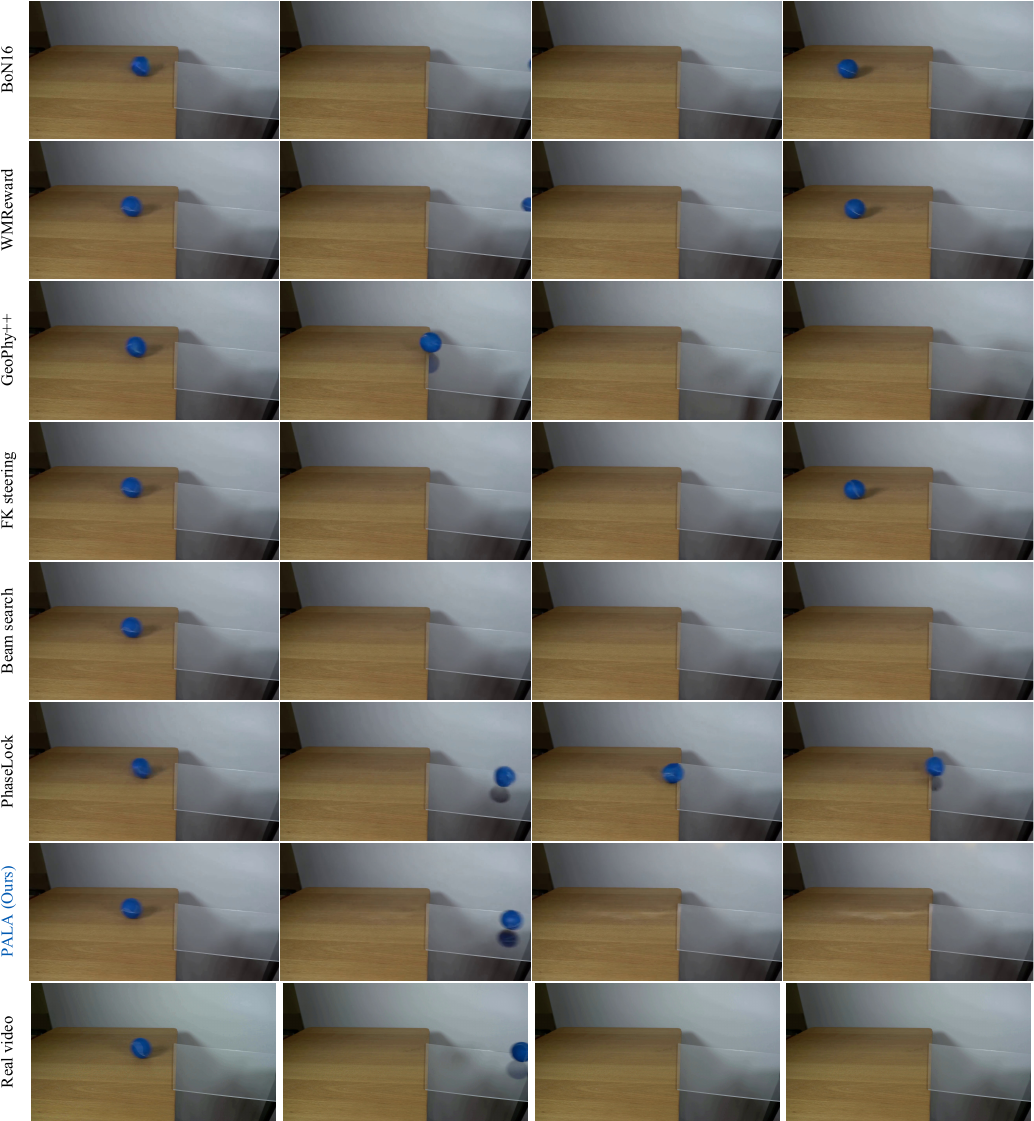}
\caption{Physical-quality comparison on the ball-rolling-on-glass example. Each row shows four frames for one method; the real-video reference is shown last.}
\label{fig:s_physics_teapot}
\end{figure*}

\begin{figure*}[!t]
\centering
\includegraphics[width=\textwidth,height=.78\textheight,keepaspectratio]{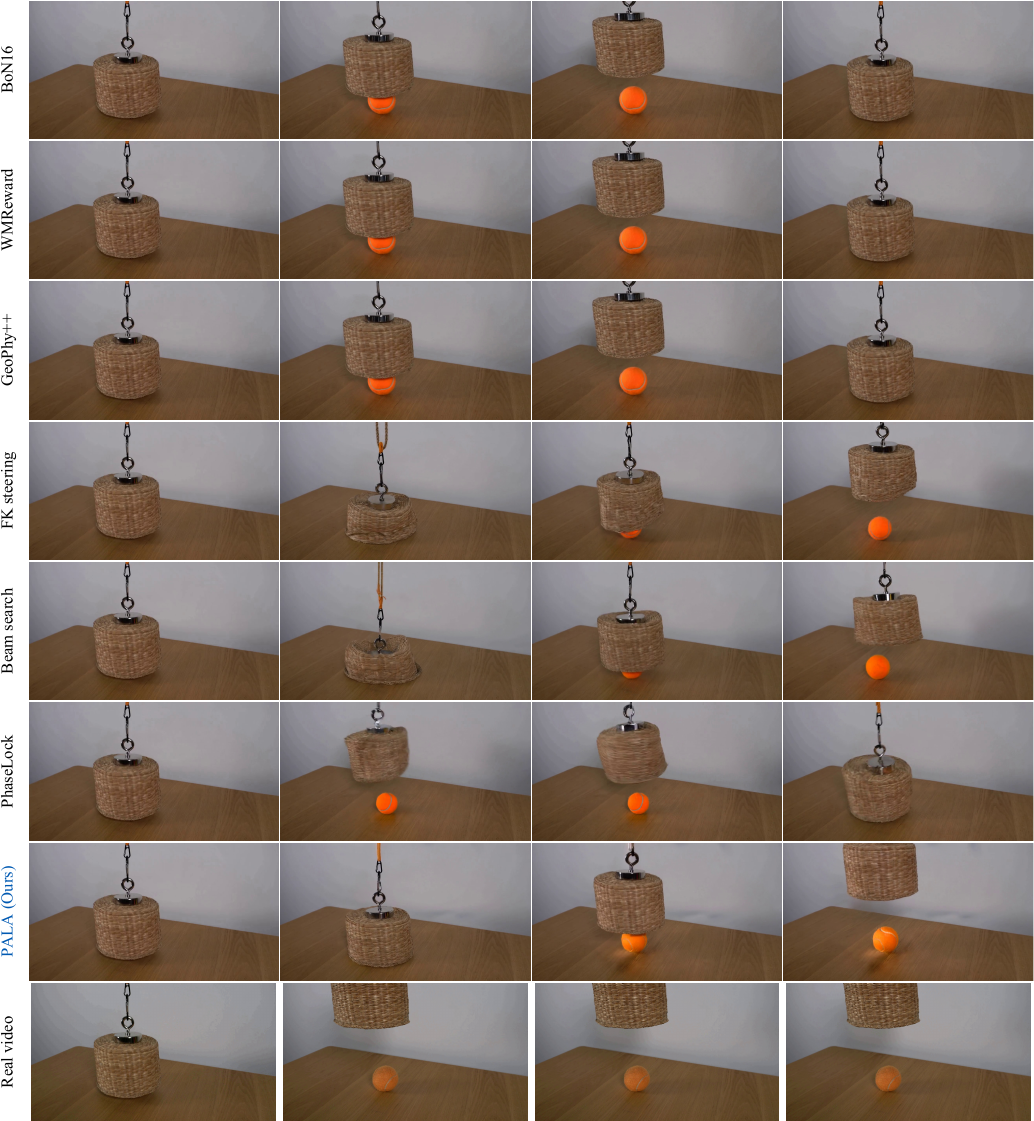}
\caption{Physical-quality comparison on the covered-ball example. Each row shows four frames for one method; the real-video reference is shown last.}
\label{fig:s_physics_covered_ball}
\end{figure*}

\begin{figure*}[!t]
\centering
\includegraphics[width=\textwidth,height=.78\textheight,keepaspectratio]{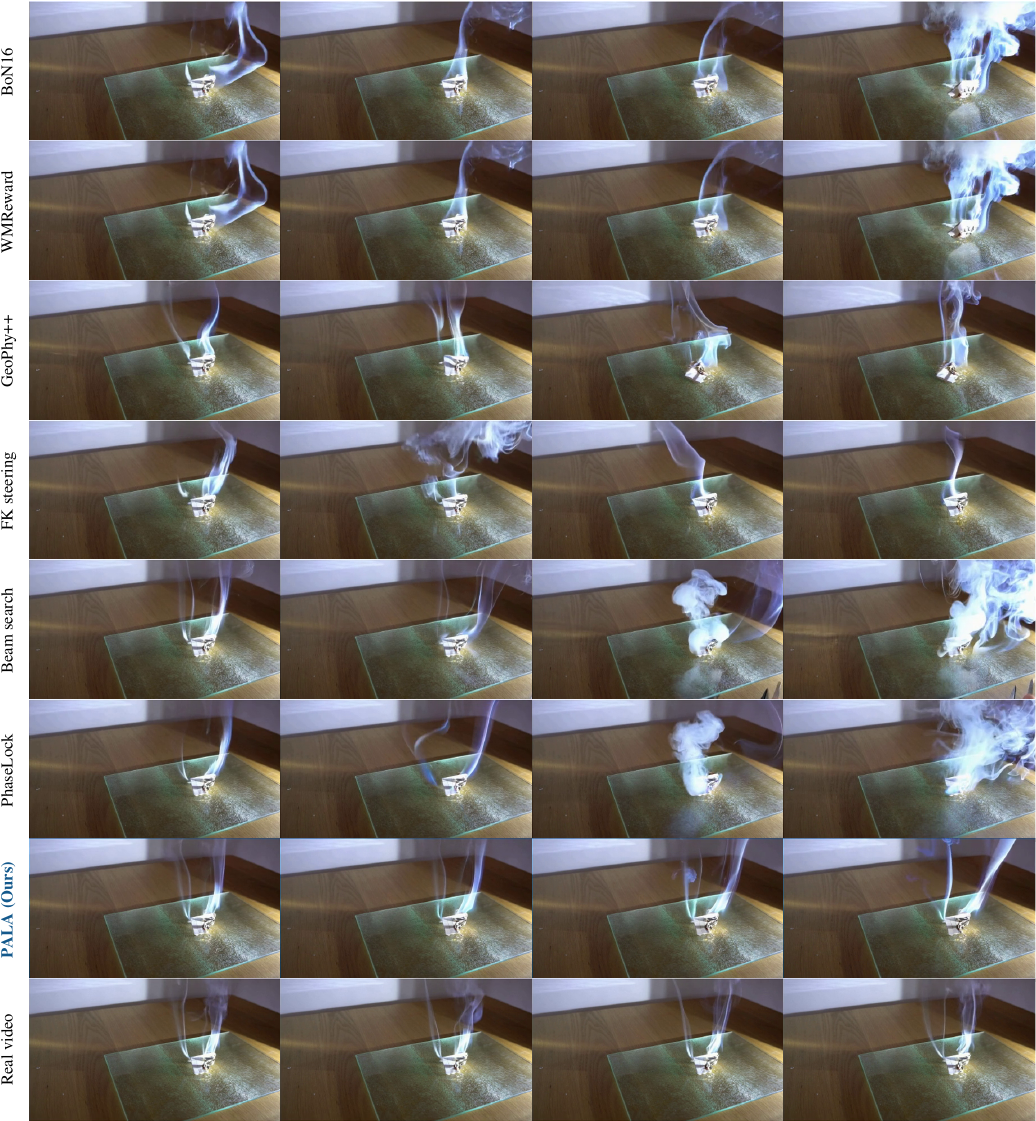}
\caption{Physical-quality comparison on the paper-smoke example. Each row shows four frames for one method; the real-video reference is shown last.}
\label{fig:s_physics_paper_smoke}
\end{figure*}

\bfsection{Physical plausibility}
To complement \cref{fig:qualitative} of the main paper, \cref{fig:s_physics_examples,fig:s_physics_teapot,fig:s_physics_covered_ball,fig:s_physics_paper_smoke} present additional comparisons of physical plausibility between PALA and the baselines.
These comparisons examine object motion and interactions over time, complementing the quantitative physical scores.

\begin{figure*}[!t]
\centering
\includegraphics[width=\textwidth]{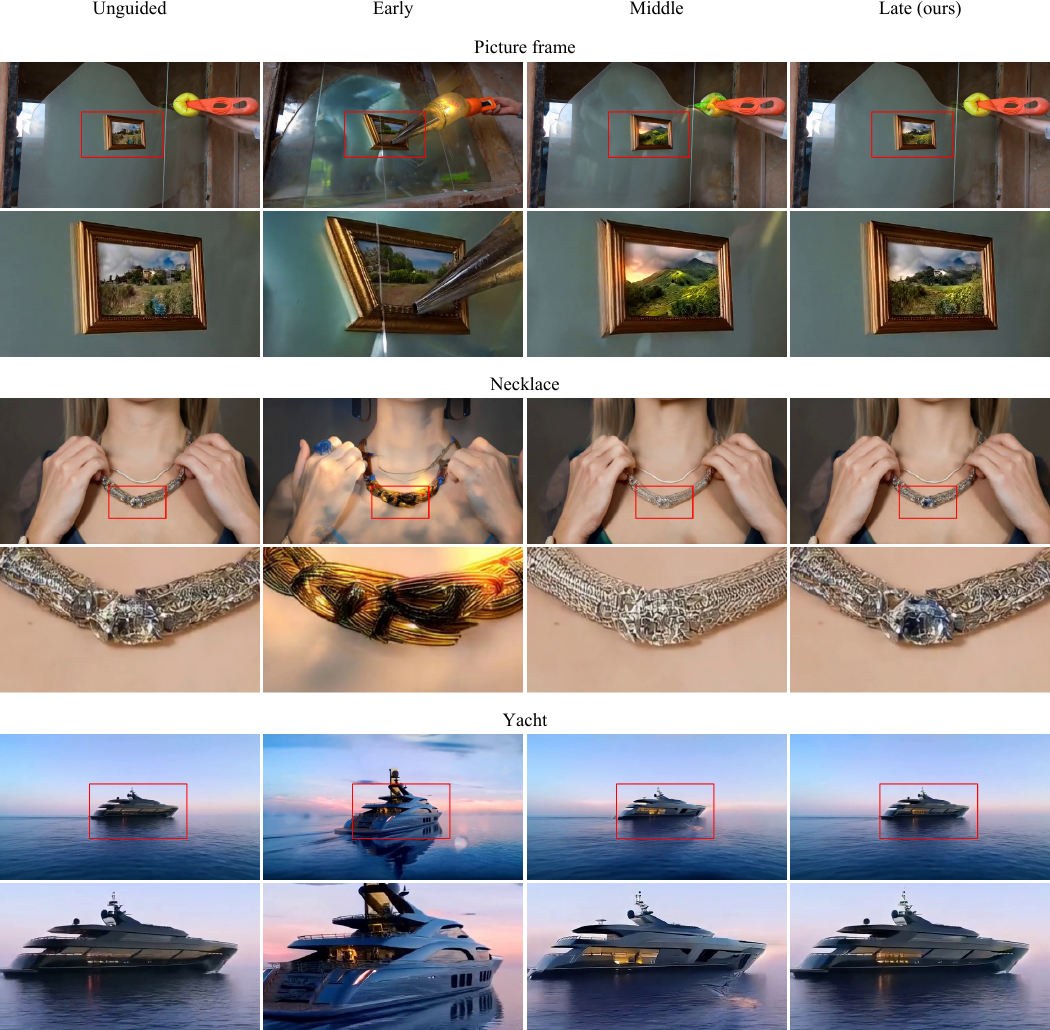}
\caption{Additional examples for \cref{fig:window_examples} of the main paper. Rows show the ``picture frame'', ``necklace'', and ``yacht'' scenes; columns show unguided, early, middle, and late guidance (ours). Each cell shows the full frame above its magnified region. Red boxes \mbox{indicate the enlarged regions.}}
\label{fig:s_guidance_three_scenes}
\end{figure*}

\bfsection{Aesthetic guidance}
To illustrate the effect of guidance timing, \cref{fig:s_guidance_three_scenes} compares unguided videos with videos generated using early, middle, or late aesthetic guidance on three additional scenes, extending \cref{fig:window_examples} of the main paper.
Within each scene, full frames show changes in overall structure, while magnified regions reveal changes in texture and detail.

\clearpage

\clearpage

\clearpage

\clearpage

\end{document}